\documentclass[lettersize,journal]{IEEEtran}
\usepackage{amsmath,amsfonts}
\usepackage{algorithmic}
\usepackage{algorithm}
\usepackage{array}
\usepackage[caption=false,font=normalsize,labelfont=sf,textfont=sf]{subfig}
\usepackage{textcomp}
\usepackage{stfloats}
\usepackage{url}
\usepackage{verbatim}
\usepackage{graphicx}
\usepackage{cite}
\usepackage{graphicx}
\usepackage{enumitem}
\usepackage{multirow}
\usepackage{booktabs}
\usepackage[colorlinks=true,
            linkcolor=blue,
            citecolor=blue,
            urlcolor=blue]{hyperref}

\begin{document}

\title{H2RBoxGeo: Weakly Supervised Rotated Box Learning for Cross-View Object Geo-Localization}

\author{Bo Lv, Le Wu, Xinwang Xiao, Guoqi Wang, Yingying Zhu*
\thanks{This paper was produced by the IEEE Publication Technology Group. They are in Piscataway, NJ.}
\thanks{Manuscript received April 19, 2021; revised August 16, 2021.}}

\markboth{Journal of \LaTeX\ Class Files,~Vol.~14, No.~8, August~2026}%
{Shell \MakeLowercase{\textit{et al.}}: A Sample Article Using IEEEtran.cls for IEEE Journals}

\IEEEpubid{0000--0000/00\$00.00~\copyright~2026 IEEE}

\maketitle

\begin{abstract}
         Cross-View Object Geo-Localization (CVOGL) aims to localize a query-specified target by establishing object-level correspondence between the query target and its corresponding instance in a geo-referenced reference image. Existing methods usually represent object locations with horizontal bounding boxes (HBBs). However, many objects in remote sensing images exhibit diverse geometric layouts, for which HBBs provide limited geometric representations and often fail to accurately capture object locations and spatial extents, thereby restricting localization precision. Furthermore, due to the high annotation cost of oriented bounding boxes (OBBs) and segmentation masks, existing CVOGL datasets and methods remain predominantly focused on HBB-based localization. To address this gap, we formulate HBB-to-OBB CVOGL, a weakly supervised localization task that aims to learn OBB representations across views using only HBB annotations. To facilitate research on this problem and support standardized evaluation, we construct the CVROGL dataset and establish a corresponding benchmark. We further propose H2RBoxGeo, a weakly supervised framework for learning OBB localization from HBB-only supervision. Extensive experiments on CVROGL show that, despite using only HBB annotations, H2RBoxGeo learns effective OBB representations and achieves state-of-the-art performance across most OBB localization metrics, demonstrating that accurate localization can be achieved under low-cost HBB supervision.
\end{abstract}


\section{Introduction}

\begin{figure}[t]
    \centering
    \includegraphics[width=1\linewidth]{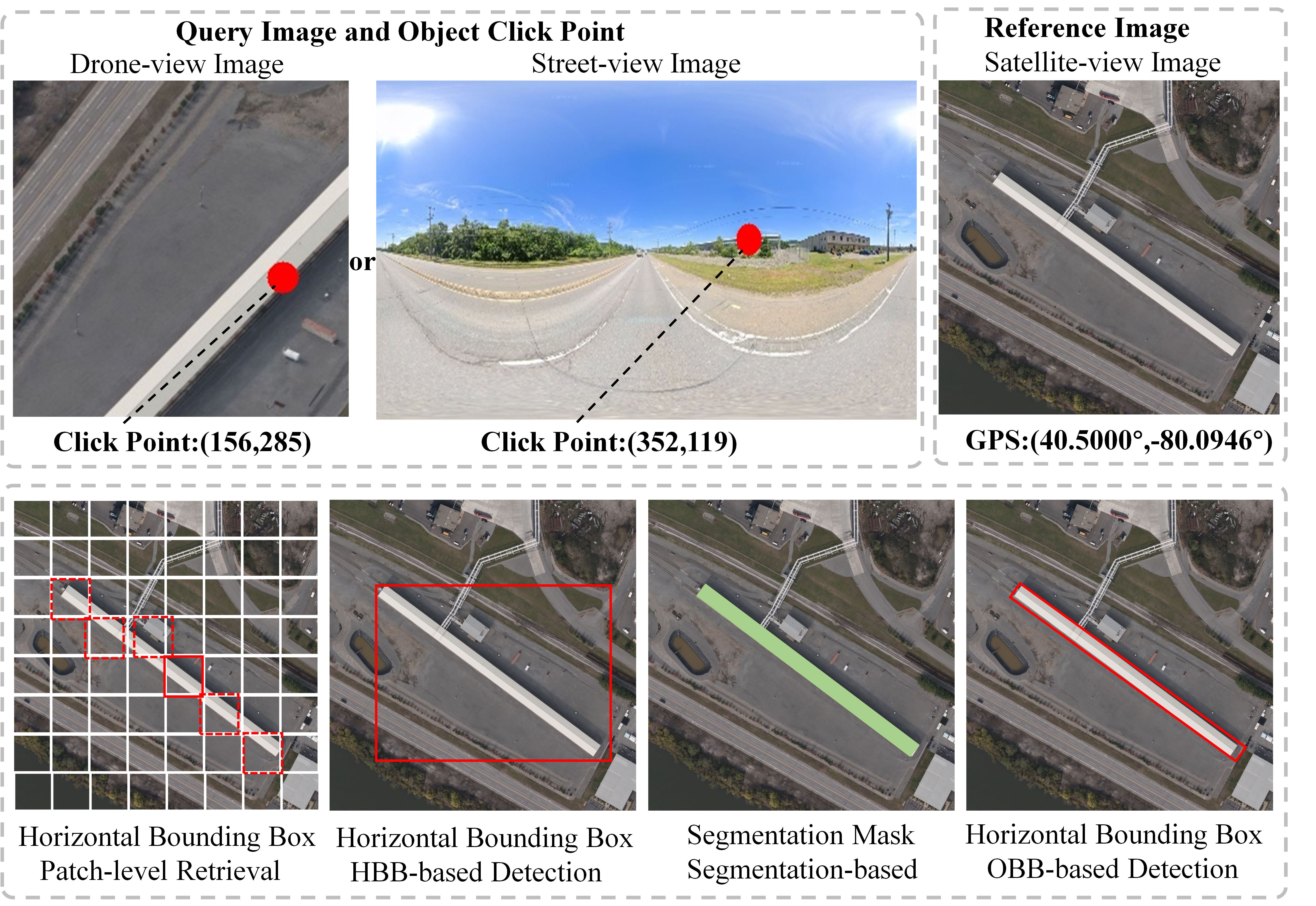}
    \caption{
    Illustration of the cross-view object geo-localization task and comparison of different localization schemes. 
    In the upper part, given a query image from either the drone view or the street view with an object click point, the goal is to localize the corresponding target in the satellite-view reference image. 
    In the lower part, existing retrieval-based methods provide coarse patch-level localization, while HBB-based detection introduces large background regions for oriented objects. 
    Segmentation-based localization can describe object boundaries more precisely but requires costly pixel-level annotations. 
    In contrast, OBB-based detection offers a tighter and more annotation-efficient representation for oriented objects, making it more suitable for precise cross-view object geo-localization.
    }
    \label{fig:H2Rbox_task}
\end{figure}

As illustrated in the upper part of Fig.~\ref{fig:H2Rbox_task}, cross-view object geo-localization takes a drone- or street-view query image with an object click point as input and aims to locate the corresponding target in a geo-referenced satellite reference image. This technology has been widely applied to various scenarios, including autonomous driving support \cite{shi2023boosting}, urban navigation in densely populated areas \cite{li2019cross,mirowski2018learning}, smart city applications \cite{hong2021multimodal,sun2019streaming}, and disaster assessment and monitoring \cite{chini2008exploiting,kumar2012environmental}.

As shown in the lower part of Fig.~\ref{fig:H2Rbox_task}, existing CVOGL methods mainly rely on patch-level regions, horizontal bounding boxes (HBBs), or segmentation masks to represent target locations. 
Patch-based retrieval methods~\cite{hu2018cvm,yang2021cross,zhu2022transgeo,ge2024multi,lv2024direction,zhang2024geodtr+,zhang2024aligning,shi2019spatial} divide the satellite reference image into fixed-size candidates, which often provide only coarse localization because fixed-size patches cannot accommodate the diverse object scales and spatial extents in satellite images.
HBB-based methods~\cite{sun2023cross} provide more explicit object extents with low annotation cost, i.e., about $34.5$ seconds per box~\cite{papadopoulos2017extreme}, but their axis-aligned representation is often insufficient for precise object localization and may include substantial background regions. To achieve more precise object representations beyond HBBs, recent work~\cite{zhang2025breaking} adopts segmentation masks to represent cross-view target locations. Segmentation-based localization provides finer object boundaries, but requires dense pixel-level annotations that take roughly 79~s per object~\cite{maninis2018deep}, making large-scale deployment expensive.

Oriented bounding boxes (OBBs) provide a more precise geometric representation by jointly describing object location and spatial extent, and have been widely used in remote sensing object detection~\cite{yang2021learning}.
Motivated by this, we introduce an HBB-supervised OBB localization paradigm for CVOGL, which uses only low-cost HBB annotations for training while predicting OBBs at inference. 
This formulation improves geometric expressiveness beyond conventional HBB-based localization without relying on costly OBB or mask annotations.

HBB-to-OBB CVOGL presents intertwined challenges in both cross-view correspondence and weak geometric supervision. The model must identify the query-specified target in a satellite reference image under large viewpoint gaps, complex backgrounds, and visually similar distractors, while learning more precise object geometry from weak HBB supervision. This requires preserving query-target consistency across views and learning effective geometric representations under limited supervision.

We then propose H2RBoxGeo, a weakly supervised framework for learning OBB-based localization in CVOGL from HBB-only supervision. The framework consists of a three-branch feature extraction network, a cross-view feature fusion module, and a detection head. To effectively capture both target-specific characteristics and surrounding contextual cues, we design a dual-domain adaptive cross-view perception module (DACPM) that dynamically balances and integrates complementary spatial- and frequency-domain information. Furthermore, since all branches process the same query target, their localization predictions should remain consistent. Accordingly, we introduce a target consistency loss to enforce consistency among the localization predictions of different branches. Experiments across multiple localization settings show that H2RBoxGeo can achieve effective OBB-based localization using only HBB supervision during training.

The main contributions of this paper are summarized as follows:
\begin{itemize}
    \item We formulate HBB-to-OBB CVOGL, a weakly supervised OBB-based localization task that predicts OBBs from HBB-only annotations. To enable standardized evaluation, we construct CVROGL as a benchmark with OBB annotations and standardized evaluation protocols.

    \item To address HBB-to-OBB CVOGL, we propose H2RBoxGeo, a weakly supervised framework for learning OBB-based localization without OBB supervision. Since cross-view localization requires both semantic cues for reliable cross-view correspondence and fine-grained geometric cues for precise localization, we design a dual-domain adaptive cross-view perception module (DACPM) to integrate complementary spatial- and frequency-domain information. Furthermore, we introduce a target consistency loss to enforce consistent localization predictions for the same target across different branches.

    \item Extensive experiments show that H2RBoxGeo achieves state-of-the-art performance in both HBB-output and OBB localization settings, while requiring only low-cost HBB annotations for training.
\end{itemize}

\section{related work}




\noindent\textbf{Cross-View Object Geo-Localization.}
Cross-view geo-localization has been widely studied as an image-level retrieval problem, where the goal is to match a query image to a geo-referenced reference image captured from another viewpoint~\cite{shi2019spatial,zhu2021vigor,shen2023mccg,deuser2023sample4geo,zhang2023cross,li2024hadgeo,regmi2019bridging,zhang2024aligning,li2024unleashing,mi2025congeo,xia2025adapting}. These methods provide a foundation for cross-view matching by learning view-invariant representations, but their outputs are usually limited to entire images or coarse spatial regions. 
This makes them insufficient for applications that require locating a specific target object.

Cross-view object geo-localization (CVOGL) addresses this limitation by localizing a query-specified target in a geo-referenced image captured from another viewpoint. DetGeo~\cite{sun2023cross} first introduced this task and formulated it as HBB-based object localization. Subsequent methods have improved CVOGL through query-target encoding, positional modeling, cross-view feature fusion, attention-based interaction, hard-sample mining, multi-scale representation, or anchor-free prediction~\cite{li2025vageo,huang2025object,zhang2025halo,hisymgeo}. These methods advance object-level localization, but their outputs remain restricted to horizontal bounding boxes (HBBs).

Existing CVOGL datasets also mainly follow HBB-level or mask-level annotation protocols. CVOGL~\cite{sun2023cross}  provides HBB annotations and establishes the basic benchmark for cross-view object geo-localization. CVOGL-Dark~\cite{zhang2025halo} extends CVOGL to nighttime scenes, while MoP-UAV~\cite{MOPT} explores multimodal query representations. CVOGL-Seg~\cite{zhang2025breaking} further relabels CVOGL with segmentation masks and reformulates cross-view object localization as a segmentation task. Although HBB annotations are efficient to obtain, their axis-aligned formulation often results in coarse geometric approximation and unnecessary background inclusion, limiting localization precision in remote sensing scenarios.

\noindent\textbf{Weakly Supervised Oriented Bounding Box Learning.}
OBB-based object representation have been widely studied for remote sensing images, where precise geometric localization is critical for objects with diverse spatial layouts. Compared with HBBs, OBBs provide a more precise geometric representation by tightly describing object locations and spatial extents. However, fully supervised OBB detection requires oriented Bounding Box annotations, which are more expensive to obtain than HBB annotations. To reduce annotation cost, weakly supervised OBB learning methods learn OBBs from lower-cost supervision, including image-level labels~\cite{tan2023wsodet}, point annotations~\cite{luo2024pointobb,ren2024pointobb,yu2024point2rbox}, and HBB annotations~\cite{yang2210h2rbox,yu2023h2rbox,lee2025abbspo}.

Among these settings, HBB-supervised methods are most relevant to our work because they can directly reuse existing HBB annotations. H2RBox~\cite{yang2210h2rbox} learns OBBs from consistency across rotated views, and H2RBox-v2~\cite{yu2023h2rbox} further exploits geometric consistency across rotated and flipped views. ABBSPO~\cite{lee2025abbspo} improves the compatibility between HBB supervision and predicted OBB geometry by addressing scale mismatch in HBB-supervised oriented detection. These methods demonstrate the feasibility of learning OBB representations from HBB supervision without direct OBB annotations.

Inspired by weakly supervised OBB learning methods, we introduce HBB-to-OBB learning into CVOGL, enabling OBB-based localization to be jointly learned with cross-view object correspondence under HBB-only supervision.

\begin{figure*}
    \centering
  \includegraphics[width=1\linewidth]{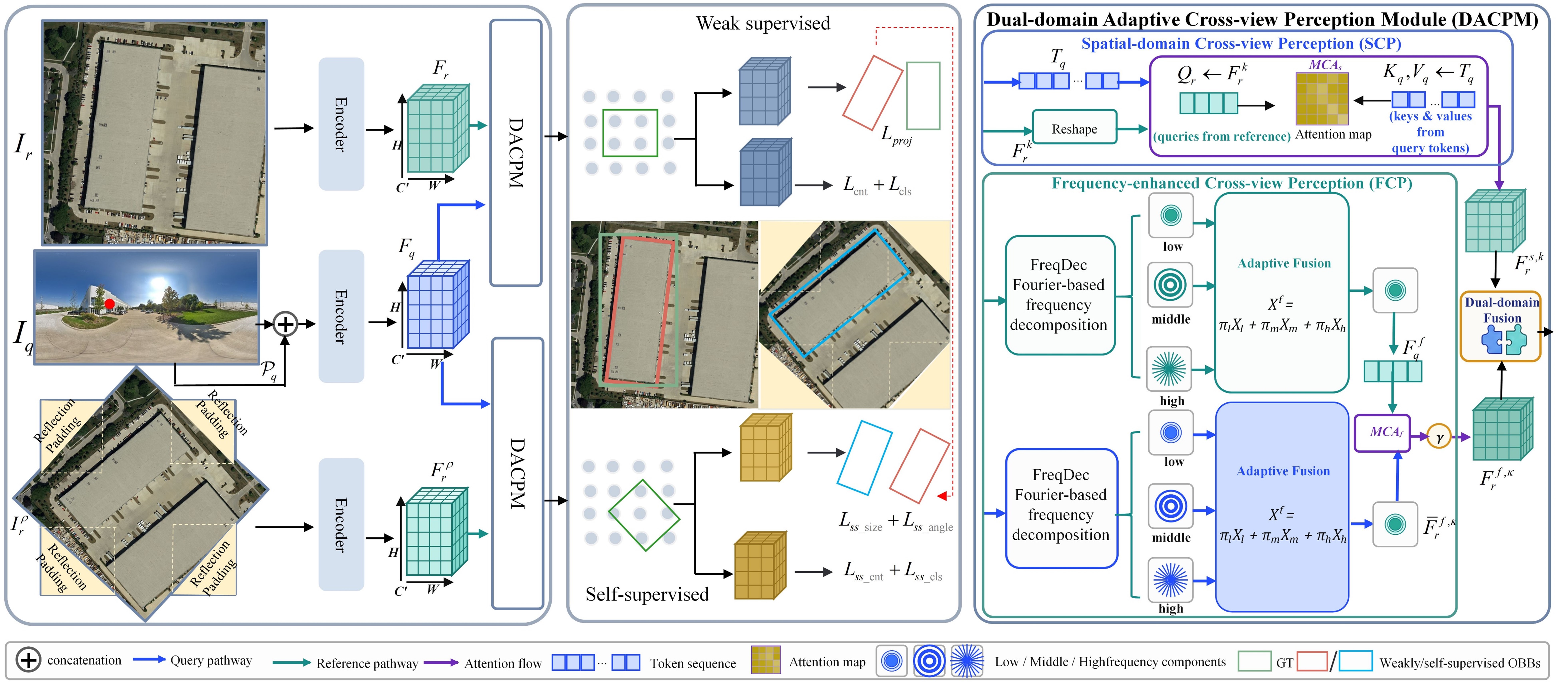}
  \caption{Overview of H2RBoxGeo for weakly supervised cross-view oriented object geo-localization. The left panel shows the click-guided query image and the original and rotated satellite reference images. The middle panel illustrates OBB prediction with HBB supervision in the original reference branch and rotation-based self-supervision in the rotated branch. The right panel details the Dual-domain Adaptive Cross-view Perception Module (DACPM), which combines spatial cross-view attention with frequency-enhanced interaction and adaptively weights low-, mid-, and high-frequency components. Green outlines indicate regions derived from HBB annotations. Red and blue boxes denote OBB predictions associated with the original and rotated reference branches, respectively.}
  \label{fig:CVMOGL}
  \vspace{-1.5em}
\end{figure*}


\section{Method}
In this section, we first formulate the HBB-to-OBB cross-view object geo-localization task and clarify its difference from existing cross-view geo-localization settings. 
We then present the overall pipeline of the proposed \textbf{H2RBoxGeo} framework, including feature extraction, spatial-frequency dual-domain cross-view fusion, and weakly/self-supervised optimization, as illustrated in Fig.~\ref{fig:CVMOGL}.

\subsection{Problem Formulation}
Given a query image $\mathcal{I}_q$ with a click point $p$ and an overhead reference image $\mathcal{I}_r$, cross-view object geo-localization aims to localize the query-specified object in $\mathcal{I}_r$. Existing schemes mainly use horizontal bounding boxes (HBBs) or segmentation masks to represent the target location. Differently, we formulate an HBB-to-OBB setting, where only HBB annotations are provided during training, while oriented bounding boxes (OBBs) are expected at inference.

Formally, we denote the training set as
$
\mathcal{D}=\{(\mathcal{I}_q^i,p^i,\mathcal{I}_r^i,b_i^h)\}_{i=1}^{N},
$
where $b_i^h=(x_1^i,y_1^i,x_2^i,y_2^i)$ is the HBB annotation. Existing HBB-based methods learn
$
(\mathcal{I}_q,p,\mathcal{I}_r)\mapsto b^h,
$
whereas our goal is
$
(\mathcal{I}_q,p,\mathcal{I}_r)\mapsto b^r,
$
with $b^r=(c_x,c_y,w,h,\theta)$. The absence of OBB annotations makes it challenging to learn fine-grained geometric representations from HBB-only supervision.

\subsection{Click-Guided Cross-View Feature Encoding}

Given the query image $\mathcal{I}_q$, the query object click point $p_c$, and the reference image $\mathcal{I}_r$, we first encode the click point into an explicit target indication map $\mathcal{P}_q$. 
Following the click point encoding strategy in~\cite{sun2023cross}, the response of $\mathcal{P}_q$ is centered at $p_c$ and smoothly decays toward surrounding regions. 
Such a click representation provides a spatial prior for the query image, indicating which object is expected to be localized and facilitating the propagation of target-specific information from the query view to the satellite reference image. 
Let the query image have height $H$ and width $W$.
For each spatial location $(i,j)$, the value of the click representation map is defined as
\begin{equation}
    \mathcal{P}_q(i,j)
    =
    \left(
    1 -
    \frac{\left\| \mathbf{z}(i,j)-p_c \right\|_2}
    {\sqrt{H^2+W^2}}
    \right)^2 ,
\end{equation}
where $0 \leq i < H$, $0 \leq j < W$, and $\mathbf{z}(i,j)$ denotes the coordinate vector of location $(i,j)$. 
This formulation assigns the highest response to the click point and smoothly decreases the response toward surrounding regions.

The generated click representation map is then channel-wise concatenated with the query image and passed through a lightweight convolutional adapter:
$
    \widetilde{\mathcal{I}}_q
    =
    \phi([\mathcal{I}_q;\mathcal{P}_q]),
$
where $[\cdot;\cdot]$ denotes channel-wise concatenation and $\phi(\cdot)$ denotes the convolutional adapter. 
This operation injects target-level spatial guidance into the query branch while keeping the visual encoder unchanged.

The shared encoder $E(\cdot)$ extracts dense feature maps from the indication-aware query image, the reference image, and the rotated reference image:
\begin{equation}
    F_q = E(\widetilde{\mathcal{I}}_q), \qquad
    F_r = E(\mathcal{I}_r), \qquad
    F_r^{\rho}=E(\mathcal{I}_r^{\rho}),
\end{equation}
where $F_q,F_r,F_r^{\rho}\in\mathbb{R}^{B\times D\times H'\times W'}$, and $\mathcal{I}_r^{\rho}=\mathcal{R}_{\rho}(\mathcal{I}_r)$ denotes the rotated reference image used only during training for rotation-equivariant self-supervision. 
During inference, the rotated branch is removed.

After feature encoding, we obtain the click-guided query feature $F_q$, the reference feature $F_r$, and the rotated-reference feature $F_r^{\rho}$. 
Since the reference image has no explicit indication of the queried target, directly using $F_r$ for localization may produce ambiguous responses from irrelevant regions. 
Therefore, we introduce a spatial-frequency dual-domain cross-view fusion module to inject target-aware query information into the reference representation. 
This module transfers the semantic and contextual cues of the queried object to the reference features, enabling them to focus on target-related regions while preserving geometry-sensitive structural information for precise OBB-based localization.

\subsection{Spatial-Frequency Dual-Domain Cross-View Perception}

Given the encoded query feature $F_q$ and the reference features $F_r^{\kappa}$ with $\kappa\in\{0,\rho\}$, where $F_r^{0}=F_r$ and $F_r^{\rho}$ denotes the rotated reference feature, H2RBoxGeo performs cross-view fusion in two complementary domains. 
The spatial branch captures semantic correspondence between the click-guided query target and reference locations, providing target-level matching cues. 
The frequency-enhanced branch complements it by capturing fine-grained structural cues from the reference features, which improves the geometric representation for OBB-based localization.

\subsection{Spatial-Frequency Dual-Domain Cross-View Perception}

Given the encoded query feature $F_q$ and the reference features $F_r^{\kappa}$ with $\kappa\in\{0,\rho\}$, where $F_r^{0}=F_r$ and $F_r^{\rho}$ denotes the rotated reference feature, H2RBoxGeo performs cross-view feature interaction in both spatial and frequency domains. The spatial branch focuses on semantic correspondence between the click-guided query target and reference locations, while the frequency-enhanced branch incorporates structural information from different frequency bands to complement spatial-domain perception.

\subsection{Spatial-Frequency Dual-Domain Cross-View Perception}

Given the encoded query feature $F_q$ and the reference features $F_r^{\kappa}$ with $\kappa\in\{0,\rho\}$, where $F_r^{0}=F_r$ and $F_r^{\rho}$ denotes the rotated reference feature, H2RBoxGeo performs cross-view fusion in two complementary domains. The spatial branch captures semantic correspondence between the click-guided query target and reference locations, providing target-level matching cues. The frequency-enhanced branch complements it by capturing fine-grained structural cues from the reference features, which improves the geometric representation for OBB-based localization.

\paragraph{Spatial-domain Cross-view Perception (SCP).}
The spatial branch injects query-target semantics into each reference location. We first flatten the query feature $F_q$ into a token sequence:
\begin{equation}
    T_q=\operatorname{Flatten}(F_q)\in\mathbb{R}^{B\times H'W'\times D}.
\end{equation}
For each reference branch, we perform cross-attention from the reference feature to the query tokens:
\begin{equation}
    F_r^{s,\kappa}
    =
    \operatorname{MCA}_{s}(F_r^{\kappa},T_q),
    \qquad \kappa\in\{0,\rho\}.
\end{equation}
Here, $F_r^{\kappa}$ provides reference-side queries, while $T_q$ provides query-side keys and values. This operation allows each reference location to selectively aggregate target-related semantic information from the click-guided query representation.

For each attention head, the cross-attention is computed as
\begin{equation}
    \operatorname{Attn}(Q_r,K_q,V_q)
    =
    \operatorname{Softmax}
    \left(
    \frac{Q_rK_q^\top}{\sqrt{d}}
    \right)V_q,
\end{equation}
where $Q_r$ is projected from $F_r^{\kappa}$, while $K_q$ and $V_q$ are projected from $T_q$, and $d$ denotes the dimension of each attention head. The cross-view interaction modules in both the spatial and frequency branches are implemented using a single Transformer layer with 12 attention heads, each with a dimension of 64. Both modules employ pre-layer normalization, residual connections, and a GEGLU feed-forward network with an expansion ratio of 4. No additional positional encoding is introduced. The reference features are retained through residual connections. The output $F_r^{s,\kappa}$ therefore retains the reference features while incorporating query-target semantic information through cross-attention.

\paragraph{Frequency-enhanced Cross-view Perception (FCP).}
While the spatial branch mainly captures semantic correspondence, precise OBB localization also benefits from fine-grained structural cues. We therefore introduce a frequency-enhanced branch to provide detail-sensitive representations and enhance geometric localization.

Given a feature map $X$, we decompose it into low-, middle-, and high-frequency components:
\begin{equation}
    \{X_l, X_m, X_h\}=\operatorname{FreqDec}(X),
\end{equation}
where $\operatorname{FreqDec}(\cdot)$ denotes Fourier-based frequency decomposition with radial masks. Both the forward and inverse Fourier transforms employ orthonormal normalization. The normalized radial frequency thresholds are set to $0.35$ and $0.70$ to partition the frequency spectrum into low-, middle-, and high-frequency bands.

The components are adaptively combined as
\begin{equation}
    X^f=\pi_lX_l+\pi_mX_m+\pi_hX_h,
    \qquad
    \pi=\operatorname{Softmax}(\eta),
\end{equation}
where $\eta\in\mathbb{R}^{3}$ denotes learnable fusion logits initialized as $\eta=(0,0,0)$. We apply this operation to the query feature and each reference branch, obtaining $F_q^f$ and $\bar{F}_r^{f,\kappa}$. The frequency-enhanced cross-view interaction is then computed as
\begin{equation}
    F_r^{f,\kappa}
    =
    \gamma\cdot
    \operatorname{MCA}_{f}
    \left(
        \bar{F}_r^{f,\kappa},
        \operatorname{Flatten}(F_q^f)
    \right),
    \qquad \kappa\in\{0,\rho\},
\end{equation}
where $\gamma$ is a learnable scaling factor initialized to $1.0$, which adaptively controls the contribution of the frequency-domain cross-view attention output. This branch preserves the spatial layout of reference features while emphasizing frequency-enhanced structural cues, complementing the semantic correspondence captured by the spatial branch.

\paragraph{Dual-domain Aggregation.}
For each reference branch, the spatial and frequency-enhanced representations are aggregated with learnable fusion coefficients:
\begin{equation}
    F_r^{*,\kappa}
    =
    \alpha F_r^{s,\kappa}
    +
    \beta F_r^{f,\kappa},
    \qquad \kappa\in\{0,\rho\}.
\end{equation}
Here, $\kappa=0$ and $\kappa=\rho$ denote the original and rotated reference branches, respectively, and $F_r^{*,0}$ is abbreviated as $F_r^*$. The coefficients $\alpha$ and $\beta$ are learnable parameters jointly optimized with the network to adaptively weight spatial semantic correspondence and frequency-enhanced structural cues, respectively, for precise OBB-based localization.

\subsection{Training Objective and Inference}

H2RBoxGeo is trained using three complementary objectives: the
HBB-supervised loss $\mathcal{L}_{\mathrm{ws}}$, the rotation
self-supervised loss $\mathcal{L}_{\mathrm{ss}}$, and the localization
consistency loss $\mathcal{L}_{\mathrm{lc}}$. Following
H2RBox~\cite{yang2210h2rbox}, we retain the original settings for
$\mathcal{L}_{\mathrm{ws}}$ and $\mathcal{L}_{\mathrm{ss}}$, and
introduce a weighting coefficient $\lambda$ to control the contribution
of $\mathcal{L}_{\mathrm{lc}}$. The overall training objective is
formulated as
\begin{equation}
    \mathcal{L}
    =
    \mathcal{L}_{\mathrm{ws}}
    +
    \mathcal{L}_{\mathrm{ss}}
    +
    \lambda\mathcal{L}_{\mathrm{lc}},
    \label{eq:overall_loss}
\end{equation}

where $\lambda$ balances the localization consistency objective with the original H2RBox objectives and is set to $0.4$ in all experiments, as determined by the parameter optimization experiments described in optimal-hyperparameter-search.

\paragraph{HBB-supervised loss.}
Following the H2RBox formulation, the original-view branch learns OBBs
from HBB annotations by jointly optimizing classification, centerness,
and horizontal projection constraints:
\begin{equation}
\begin{aligned}
    \mathcal{L}_{\mathrm{ws}}
    ={}&
    \frac{\lambda_{\mathrm{cls}}}{N_{+}}
    \sum_{i\in\Omega}
    \operatorname{FL}
    \left(p_i^{o},y_i\right)
    +
    \frac{\lambda_{\mathrm{cnt}}}{N_{+}}
    \sum_{i\in\mathcal{P}}
    \operatorname{BCE}
    \left(q_i^{o},c_i^{*}\right)
    \\
    &+
    \frac{\lambda_{\mathrm{proj}}}
    {\sum_{i\in\mathcal{P}}c_i^{*}}
    \sum_{i\in\mathcal{P}}
    c_i^{*}
    \left[
    1-
    \operatorname{GIoU}
    \left(
    \Pi(\hat{b}_i^{o}),g
    \right)
    \right].
\end{aligned}
\label{eq:weak_supervised_loss}
\end{equation}
Here, $\Omega$ denotes all feature locations, $\mathcal{P}$ is the set
of positive locations inside the annotated HBB, and
$N_{+}=|\mathcal{P}|$. The variables $p_i^{o}$ and $q_i^{o}$ denote
the classification and centerness probabilities of the original-view
branch, respectively. The binary label $y_i$ indicates whether the
feature location lies inside the HBB.

For a positive location, its centerness target is defined as
$c_i^{*}=\sqrt{
\frac{\min(l_i,r_i)}{\max(l_i,r_i)}
\frac{\min(t_i,b_i)}{\max(t_i,b_i)}}$, where
$(l_i,t_i,r_i,b_i)$ are the distances from the location to the four
HBB boundaries. The classification term $\operatorname{FL}$ is a
focal-weighted binary cross-entropy loss with $\alpha=0.25$ and
$\gamma=2$. The operator $\Pi(\cdot)$ converts a predicted OBB into
its horizontal enclosing box, while $g$ denotes the HBB annotation.

\paragraph{Rotation self-supervised loss.}
Given an image rotated by an angle $\phi$, each positive feature
location in the original view is geometrically mapped to its nearest
location in the rotated feature map. The mapped locations form the
valid correspondence set $\mathcal{M}$. The classification labels and
centerness targets of these locations are transferred to the rotated
branch, producing the self-supervised objective
\begin{equation}
\begin{aligned}
    \mathcal{L}_{\mathrm{ss}}
    ={}&
    \frac{1}{\widetilde{N}_{+}}
    \sum_{j\in\Omega}
    \operatorname{FL}
    \left(
    p_j^{r},\widetilde{y}_j
    \right)
    +
    \frac{\lambda_{\mathrm{cnt}}}{|\mathcal{M}|}
    \sum_{i\in\mathcal{M}}
    \operatorname{BCE}
    \left(
    q_{\pi_{\phi}(i)}^{r},
    c_i^{*}
    \right).
\end{aligned}
\label{eq:self_supervised_loss}
\end{equation}
Here, $p_j^{r}$ and $q_j^{r}$ are the classification and centerness
probabilities of the rotated-view branch. The function
$\pi_{\phi}(i)$ maps an original-view location $i$ to its corresponding
rotated-view location, $\widetilde{y}_j$ is the transferred
classification pseudo-label, and $\widetilde{N}_{+}$ is the number of
positive locations in the rotated branch. This objective encourages
the classification and centerness responses to remain equivariant
under image rotation.

\paragraph{Localization consistency loss.}
Let $\hat{b}_i^{o}$ be the OBB predicted at location $i$ in the
original view. The prediction is transformed into the rotated
coordinate system as
$\bar{b}_i^{r}=T_{\phi}(\hat{b}_i^{o})$ and compared with the
rotated-view prediction $\hat{b}_{\pi_{\phi}(i)}^{r}$. The localization
consistency loss is defined as
\begin{equation}
    \mathcal{L}_{\mathrm{lc}}
    =
    \frac{1}
    {\sum_{i\in\mathcal{M}}c_i^{*}}
    \sum_{i\in\mathcal{M}}
    c_i^{*}
    \left[
    \ell_{\mathrm{center}}^{i}
    +
    \min
    \left(
    \ell_{\mathrm{same}}^{i},
    \ell_{\mathrm{swap}}^{i}
    \right)
    \right].
    \label{eq:localization_consistency_loss}
\end{equation}
The term $\ell_{\mathrm{center}}^{i}$ applies Smooth L1 loss to the
normalized center coordinates of the two predictions.
The term $\ell_{\mathrm{same}}^{i}$ compares their logarithmic width
and height and penalizes the periodic angle discrepancy using
$\sin(\Delta\theta)$. In contrast,
$\ell_{\mathrm{swap}}^{i}$ exchanges the width and height and uses
$\cos(\Delta\theta)$ to represent the equivalent $90^{\circ}$-rotated
box. Selecting the smaller term resolves the width--height exchange
ambiguity of the $le90$ OBB representation. The centerness target
$c_i^{*}$ serves as a reliability weight for every matched pair.

During inference, the rotated branch is discarded, and the OBB
candidates from the original branch are ranked by the product of their
classification and centerness scores. The highest-scoring candidate is
selected as the final localization result.

\begin{table*}[t]
\centering
\small
\setlength{\tabcolsep}{5pt}
\renewcommand{\arraystretch}{1.15}
\begin{tabular}{l cccc cccc}
\toprule
\multirow{3}{*}{Scheme}
& \multicolumn{8}{c}{Drone $\rightarrow$ Satellite \&
Ground $\rightarrow$ Satellite} \\
\cmidrule(lr){2-9}
& \multicolumn{4}{c}{Validation}
& \multicolumn{4}{c}{Test} \\
\cmidrule(lr){2-5}\cmidrule(lr){6-9}
& \shortstack{mIoU$\uparrow$\\(\%)}
& \shortstack{mDice$\uparrow$\\(\%)}
& \shortstack{AAE$\downarrow$\\($m^2$)}
& \shortstack{ME$\downarrow$\\($m$)}
& \shortstack{mIoU$\uparrow$\\(\%)}
& \shortstack{mDice$\uparrow$\\(\%)}
& \shortstack{AAE$\downarrow$\\($m^2$)}
& \shortstack{ME$\downarrow$\\($m$)} \\
\midrule
Retrieval-base
& 32.25 & 45.89 & 3736.58 & 11.98
& 31.32 & 44.84 & 3858.20 & 12.95 \\

Detection-base
& 58.16 & 71.22 & 2196.57 & 3.29
& 57.76 & 70.92 & 1945.30 & 3.08 \\

RBox-base
& \underline{74.85} & \underline{84.43}
& \underline{786.80} & \underline{3.23}
& \underline{75.78} & \underline{85.06}
& \underline{679.30} & \underline{3.02} \\

Segmentation-base
& \textbf{100.00} & \textbf{100.00}
& \textbf{0.00} & \textbf{0.00}
& \textbf{100.00} & \textbf{100.00}
& \textbf{0.00} & \textbf{0.00} \\
\bottomrule
\end{tabular}
\caption{Geometric consistency between different annotation schemes
and ground-truth instance masks. Segmentation-base represents the
mask-based upper bound.}
\label{tab:annotation_quality}
\end{table*}

\section{Experiments}
\subsection{Datasets and Settings}
\noindent\textbf{CVOGL.}
The CVOGL~\cite{sun2023cross} is a large-scale benchmark for cross-view object geo-localization. 
In this dataset, the target object in each query image is indicated by a point, while its corresponding location in the satellite reference image is annotated with a bounding box. 
CVOGL contains 5,836 high-resolution satellite images with a resolution of $1024\times1024$, 5,279 drone-view images with a resolution of $256\times256$, and 5,279 ground-view images with a resolution of $256\times512$. 
It supports two evaluation settings: Drone $\rightarrow$ Satellite and Ground $\rightarrow$ Satellite, where drone or ground images are used as queries and satellite images are used as references. 
For each setting, the dataset is split into 4,343 training samples, 923 validation samples, and 973 test samples. For each setting, the dataset is split into 4,343 training samples, 923 validation samples, and 973 test samples. Additionally, the satellite images span three different area sizes,
\(300\,\mathrm{m} \times 300\,\mathrm{m}\),
\(512\,\mathrm{m} \times 512\,\mathrm{m}\), and
\(1024\,\mathrm{m} \times 1024\,\mathrm{m}\),
adding to the dataset's complexity, utility, and challenge.

\noindent\textbf{CVOGL-Seg.}
CVOGL-Seg~\cite{zhang2025breaking} extends CVOGL by replacing bounding-box annotations in the satellite reference images with pixel-level segmentation masks. 

\noindent\textbf{CVROGL.}
CVROGL extends CVOGL with oriented bounding boxes (OBBs) for the target objects in its satellite reference images. To initialize each OBB, we derive point prompts from the original CVOGL horizontal bounding box (HBB), use SAM to generate a target mask, and fit a minimum-area enclosing rectangle to the mask. Annotators then inspect the resulting boxes against the satellite images and refine them where needed. The initial boxes obtain a mean OBB IoU of 85.85\% against the final annotations, quantifying the discrepancy between the automatic proposals and the manually refined boxes. Appendix Table 1 and Fig. 1 assess geometric consistency against independently annotated CVOGL-Seg masks. CVROGL retains the original images, query clicks, and data splits. H2RBoxGeo is trained with the original CVOGL HBBs, and the final OBBs are used for evaluation and training fully supervised baselines.

\begin{figure*}
    \centering
    \includegraphics[width=\linewidth]{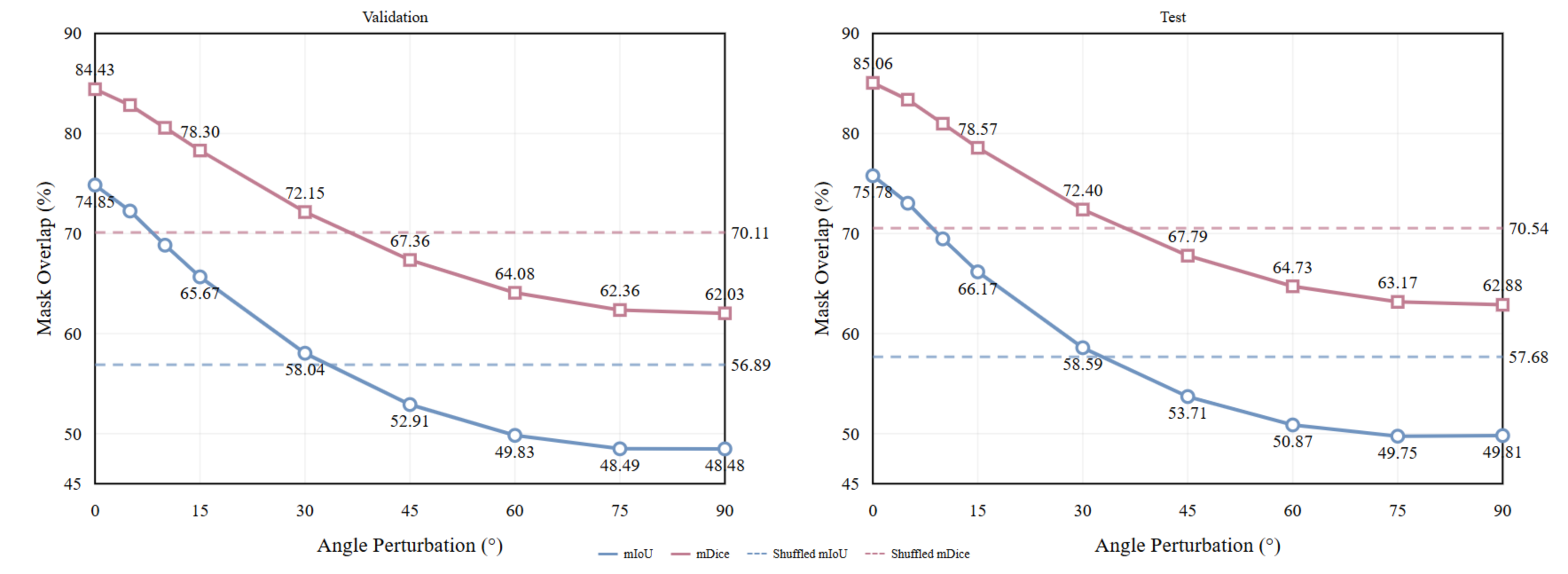}
    \caption{RBox--mask consistency under controlled angle perturbations. 
    With the box centers and side lengths fixed, only the orientations are 
    perturbed. The decreasing mIoU and mDice demonstrate the consistency 
    between the annotated RBox orientations and ground-truth masks, while 
    the shuffled-angle results provide random-orientation baselines.}
    \label{fig:rbox_mask_angle_perturbation}
\end{figure*}

\noindent\textbf{Comparison of CVOGL, CVROGL, and CVOGL-Seg.}
CVOGL, CVROGL, and CVOGL-Seg share the same images, data splits, and task settings, but differ in how target objects are represented. CVOGL employs horizontal bounding boxes (HBBs), whereas CVROGL adopts rotated bounding boxes (RBoxes) to provide a tighter geometric representation of target extent. CVOGL-Seg further provides pixel-level masks that delineate the exact object boundaries. As shown in Table~\ref{tab:annotation_quality}, the RBox-based representation substantially improves geometric consistency with the ground-truth masks over the HBB-based representation: mIoU increases from 58.16\% to 74.85\% on the validation set and from 57.76\% to 75.78\% on the test set, while mDice increases from 71.22\% to 84.43\% and from 70.92\% to 85.06\%, respectively. Meanwhile, AAE decreases from 2196.57 to 786.80~$m^2$ on validation and from 1945.30 to 679.30~$m^2$ on test. In contrast, ME changes only marginally, from 3.29 to 3.23~m and from 3.08 to 3.02~m, indicating that the improvement primarily comes from more accurate geometric representation of object extent rather than changes in target-center localization. CVOGL-Seg provides the mask-based upper bound by construction. Furthermore, Fig.~\ref{fig:rbox_mask_angle_perturbation} evaluates RBox--mask geometric consistency by fixing each RBox center and side lengths while perturbing its angle. The shuffled-angle baselines are obtained by permuting RBox orientations across instances, preserving the overall angle distribution while breaking their correspondence with the ground-truth masks. At an angle perturbation of $0^\circ$, the original annotations achieve the highest mIoU and mDice; both metrics decrease with increasing perturbation and approach or fall below the shuffled baselines, confirming that the annotated RBoxes provide instance-specific geometric alignment with the corresponding object regions.

\noindent\textbf{Experimental Settings:}
We implement H2RBoxGeo in PyTorch and use an ImageNet-pretrained
Swin Transformer-Small as the shared visual encoder. The satellite
reference images have a resolution of $1024 \times 1024$. The drone
and ground query images have resolutions of $256 \times 256$ and
$256 \times 512$, respectively (height $\times$ width). All images
are normalized using ImageNet statistics.

We train a separate model for each query-view setting for 25 epochs on NVIDIA Tesla V100 GPUs, with a total batch size of 6.
We use Adam with $\beta_1=0.9$, $\beta_2=0.999$, and zero weight decay.
The learning rate starts at $10^{-4}$ and is reduced by a factor of
ten after epochs 10 and 20. During training, we sample the reference
rotation angle uniformly from $[-45^\circ,45^\circ]$ and use
reflection padding. We select the checkpoint with the highest
validation Acc@50 for each setting.

\noindent\textbf{Evaluation Metrics:}
We adopt rotated intersection over union (rIoU) to quantify the geometric overlap between the predicted bounding box and the ground-truth OBB. Formally, given the predicted bounding box $b_i$ and its corresponding ground-truth OBB $b_i^{*}$ for the $i$-th query, rIoU is defined as
\begin{equation}
\operatorname{rIoU}(b_i,b_i^{*}) = \frac{\lvert b_i \cap b_i^{*} \rvert}{\lvert b_i \cup b_i^{*} \rvert},
\label{eq:bbox_iou}
\end{equation}
where $\lvert\cdot\rvert$ denotes the area of the corresponding region. To ensure a unified evaluation across HBB and OBB predictions, HBBs are represented as OBBs with a rotation angle of $0^\circ$.

Based on rIoU, we employ localization accuracy (Acc@$t$) as the evaluation metric, defined as the proportion of predictions whose rIoU exceeds a specified threshold $t$:
\begin{equation}
\operatorname{Acc}@t = \frac{1}{n}\sum_{i=1}^{n}\mathbb{I}\left(\operatorname{rIoU}(b_i,b_i^{*})>t\right),
\label{eq:acc_at_t}
\end{equation}
where $n$ denotes the total number of evaluated queries, and $\mathbb{I}(\cdot)$ denotes the indicator function, which returns 1 if the specified condition is satisfied and 0 otherwise. Specifically, a prediction is considered a successful localization if its rIoU with the ground-truth OBB exceeds the predefined threshold $t$. We report Acc@25, Acc@50, and Acc@75, corresponding to rIoU thresholds of $0.25$, $0.50$, and $0.75$, respectively, to evaluate localization performance under different levels of geometric precision.

On the CVOGL-Seg dataset, we adopt four evaluation metrics: mean Intersection over Union (\textbf{mIoU}), mean Dice coefficient (\textbf{mDice}), Absolute Area Error (\textbf{AAE}), and Meter Error (\textbf{ME}). Specifically, mIoU and mDice measure the spatial overlap between the predicted and ground-truth regions~\cite{deng2024memsam,everingham2010pascal}, while AAE and ME quantify the area discrepancy and meter-level localization error, respectively~\cite{zhang2025breaking}.

\subsection{Experimental Protocol}
We compare H2RBoxGeo with six state-of-the-art CVOGL approaches, including DetGeo~\cite{sun2023cross}, VAGeo~\cite{li2025vageo}, OCGNet~\cite{huang2025object}, HALO~\cite{zhang2025halo}, TROGeo~\cite{zhang2025breaking}, and HiSymGeo~\cite{hisymgeo}. To enable OBB prediction, we replace the original localization heads of these methods with a unified OBB prediction head while retaining their remaining architectures. All baseline methods are trained under full supervision using the OBB annotations of the CVROGL training set. For H2RBoxGeo, we consider two training settings: (1) full supervision using the OBB annotations of the CVROGL training set, and (2) weak supervision using only the HBB annotations of the CVOGL training set. These two settings allow us to compare H2RBoxGeo with existing methods under the same supervision conditions and to further assess its localization performance without direct OBB supervision during training. All methods are evaluated on the validation and test sets of CVROGL under both Drone $\rightarrow$ Satellite and Ground $\rightarrow$ Satellite localization settings.

\begin{table*}[t]
\centering
\scriptsize
\setlength{\tabcolsep}{2.2pt}
\renewcommand{\arraystretch}{1.15}
\begin{tabular}{l c ccc ccc ccc ccc}
\toprule
\multirow{3}{*}{Method} & \multirow{3}{*}{Supervision} & \multicolumn{6}{c}{Drone $\rightarrow$ Satellite} & \multicolumn{6}{c}{Ground $\rightarrow$ Satellite} \\
\cmidrule(lr){3-8} \cmidrule(lr){9-14}
& & \multicolumn{3}{c}{Validation} & \multicolumn{3}{c}{Test} & \multicolumn{3}{c}{Validation} & \multicolumn{3}{c}{Test} \\
\cmidrule(lr){3-5} \cmidrule(lr){6-8} \cmidrule(lr){9-11} \cmidrule(lr){12-14}
& & Acc@75 & Acc@50 & Acc@25 & Acc@75 & Acc@50 & Acc@25 & Acc@75 & Acc@50 & Acc@25 & Acc@75 & Acc@50 & Acc@25 \\
\midrule
DetGeo & Sup. & 10.62 & 46.70 & 57.42 & 9.56 & 48.10 & 57.25 & 10.62 & 38.35 & 44.20 & 9.46 & 40.39 & 45.53 \\
VAGeo & Sup. & 12.46 & 46.05 & 55.80 & 11.10 & 50.67 & 60.12 & 10.83 & 39.76 & 48.75 & 9.87 & 42.34 & 49.43 \\
OCGNet & Sup. & 10.51 & 52.44 & 62.08 & 11.92 & 55.50 & 64.75 & 12.78 & 40.63 & 48.54 & 11.51 & 42.96 & 49.23 \\
HALO & Sup. & 13.76 & 55.25 & 67.39 & 14.80 & 55.09 & 65.67 & 10.08 & 38.79 & 48.32 & 9.46 & 40.90 & 48.51 \\
TROGeo & Sup. & 17.44 & 57.42 & \textbf{69.88} & 17.78 & 63.62 & \textbf{75.44} & 13.43 & 42.04 & 50.92 & 11.82 & 41.42 & 49.13 \\
HiSymGeo & Sup. & 14.30 & 57.64 & 66.85 & 16.96 & 56.73 & 65.47 & 11.81 & 42.58 & 48.10 & 12.44 & 44.19 & 48.51 \\
\midrule
Ours  & Sup. & \textbf{29.04} & 60.24 & 65.66 & \textbf{31.76} & 63.82 & 68.24 & \textbf{25.35} & 47.56 & 51.14 & \textbf{29.60} & \textbf{50.77} & 52.62 \\
Ours  & W-Sup. & 25.35 & \textbf{60.56} & 67.61 & 27.13 & \textbf{66.19} & 72.05 & 22.10 & \textbf{48.00} & \textbf{52.00} & 23.84 & 50.05 & \textbf{53.96} \\
\bottomrule
\end{tabular}
\caption{Comparison of oriented bounding box localization performance on the CVROGL dataset. ``Sup.'' and ``W-Sup.'' denote fully supervised training with OBB annotations and weakly supervised training with HBB annotations, respectively. All results are reported in \%. The best result in each column is highlighted in bold.}
\label{tab:CVROGL_results}
\end{table*}


\subsection{Comparison with State-of-the-Art Methods.}
\noindent\textbf{Comparison under Full Supervision.}
As shown in Table~\ref{tab:CVROGL_results}, under full OBB supervision, H2RBoxGeo outperforms all baseline methods in 10 of the 12 reported evaluation results. In particular, H2RBoxGeo achieves the highest Acc@75 across both query views and evaluation splits. On the Drone $\rightarrow$ Satellite validation and test sets, H2RBoxGeo achieves Acc@75 scores of $29.04\%$ and $31.76\%$, outperforming the corresponding strongest baselines by $11.60$ and $13.98$ percentage points, respectively. Similarly, on the Ground $\rightarrow$ Satellite validation and test sets, H2RBoxGeo achieves Acc@75 scores of $25.35\%$ and $29.60\%$, corresponding to improvements of $11.92$ and $17.16$ percentage points, respectively. The performance improvements are particularly pronounced at Acc@75, whereas TROGeo maintains higher Acc@25 on both Drone $\rightarrow$ Satellite evaluation splits.

\noindent\textbf{Comparison between Weak and Full Supervision.}
When trained using only HBB annotations, H2RBoxGeo still outperforms all fully supervised baseline methods in 10 of the 12 reported evaluation results. On the Drone $\rightarrow$ Satellite test set, H2RBoxGeo achieves Acc@75 and Acc@50 scores of $27.13\%$ and $66.19\%$, exceeding the corresponding strongest baselines by $9.35$ and $2.57$ percentage points, respectively. On the Ground $\rightarrow$ Satellite test set, it achieves Acc@75, Acc@50, and Acc@25 scores of $23.84\%$, $50.05\%$, and $53.96\%$, corresponding to improvements of $11.40$, $5.86$, and $4.53$ percentage points, respectively. Compared with its fully supervised counterpart, the weakly supervised H2RBoxGeo achieves lower Acc@75 across all four evaluation settings, but higher Acc@50 in three settings and higher Acc@25 in all four settings. These results suggest that direct OBB supervision remains beneficial under a stricter localization criterion, while H2RBoxGeo trained with HBB annotations alone remains competitive with fully supervised OBB localization methods.

\begin{table*}[t]
\centering
\small
\setlength{\tabcolsep}{3.5pt}
\renewcommand{\arraystretch}{1.15}
\begin{tabular}{cc*{12}{c}}
\toprule
\multirow{3}{*}{SCP}
& \multirow{3}{*}{FCP}
& \multicolumn{6}{c}{Drone $\rightarrow$ Satellite}
& \multicolumn{6}{c}{Ground $\rightarrow$ Satellite} \\
\cmidrule(lr){3-8} \cmidrule(lr){9-14}
&
& \multicolumn{3}{c}{Validation}
& \multicolumn{3}{c}{Test}
& \multicolumn{3}{c}{Validation}
& \multicolumn{3}{c}{Test} \\
\cmidrule(lr){3-5} \cmidrule(lr){6-8}
\cmidrule(lr){9-11} \cmidrule(lr){12-14}
&
& Acc@75 & Acc@50 & Acc@25
& Acc@75 & Acc@50 & Acc@25
& Acc@75 & Acc@50 & Acc@25
& Acc@75 & Acc@50 & Acc@25 \\
\midrule
$\times$
& $\times$
& 21.24 & 47.78 & 52.65
& 21.17 & 52.21 & 56.22
& 17.23 & 45.07 & 50.70
& 20.14 & 48.20 & 53.75 \\

$\checkmark$
& $\times$
& 20.80 & 56.99 & 66.09
& 22.71 & 61.36 & 69.48
& 21.34 & 45.40 & 49.51
& \textbf{24.15} & 49.33 & 53.55 \\

$\times$
& $\checkmark$
& 23.84 & 59.05 & \textbf{68.91}
& 23.64 & 62.90 & 71.33
& 19.61 & 45.40 & 50.70
& 19.42 & 47.89 & 52.42 \\

$\checkmark$
& $\checkmark$
& \textbf{25.35} & \textbf{60.56} & 67.61
& \textbf{27.13} & \textbf{66.19} & \textbf{72.05}
& \textbf{22.10} & \textbf{48.00} & \textbf{52.00} & 23.84 & \textbf{50.05} & \textbf{53.96} \\
\bottomrule
\end{tabular}
\caption{Ablation study of SCP and FCP on the CVROGL dataset using eight-point ground-truth annotations.}
\label{tab:trogeo_variants}
\end{table*}

\begin{table}[t]
\centering
\small
\setlength{\tabcolsep}{6pt}
\renewcommand{\arraystretch}{1.15}
\begin{tabular}{cccccc}
\toprule
\multirow{3}{*}{$\mathcal{L}_{lc}$}
& \multirow{3}{*}{DACPM}
& \multicolumn{4}{c}{Ground $\rightarrow$ Satellite} \\
\cmidrule(lr){3-6}
& & \multicolumn{2}{c}{Validation}
& \multicolumn{2}{c}{Test} \\
\cmidrule(lr){3-4} \cmidrule(lr){5-6}
& & Acc@50 & Acc@25 & Acc@50 & Acc@25 \\
\midrule
$\times$     & $\times$     & 44.53 & 49.08 & 47.38 & 51.59 \\
$\times$     & $\checkmark$ & 46.80 & 51.03 & 47.89 & 51.90 \\
$\checkmark$ & $\times$     & 45.07 & 50.70 & 48.20 & 53.75 \\
$\checkmark$ & $\checkmark$ & \textbf{48.00} & \textbf{52.00}
                              & \textbf{50.05} & \textbf{53.96} \\
\bottomrule
\end{tabular}
\caption{Ablation study of $\mathcal{L}_{lc}$ and DACPM for ground-to-satellite localization on the CVOGL dataset.}
\label{tab:lcl_dacpm_ablation}
\end{table}

\begin{table*}
\centering
\small
\setlength{\tabcolsep}{5pt}
\renewcommand{\arraystretch}{1.12}
\begin{tabular}{lcccccccc}
\toprule
\multirow{3}{*}{Method}
& \multicolumn{4}{c}{Ground $\rightarrow$ Drone}
& \multicolumn{4}{c}{Drone $\rightarrow$ Ground} \\
\cmidrule(lr){2-5} \cmidrule(lr){6-9}
& \multicolumn{2}{c}{Validation}
& \multicolumn{2}{c}{Test}
& \multicolumn{2}{c}{Validation}
& \multicolumn{2}{c}{Test} \\
\cmidrule(lr){2-3} \cmidrule(lr){4-5}
\cmidrule(lr){6-7} \cmidrule(lr){8-9}
& Acc@50 & Acc@25
& Acc@50 & Acc@25
& Acc@50 & Acc@25
& Acc@50 & Acc@25 \\
\midrule
DetGeo   & 38.03 & 43.34 & 39.67 & 45.73 & 23.19 & 38.24 & 22.92 & 38.75 \\
OCGNet   & 24.38 & 36.73 & 24.25 & 33.92 & 22.75 & 32.18 & 21.07 & 30.83 \\
HALO     & 35.10 & 44.96 & 37.10 & 45.43 & 22.97 & 32.18 & 26.10 & 34.64 \\
TROGeo   & 41.60 & 48.75 & 43.58 & 50.15 & 32.94 & 38.68 & 33.61 & 38.34 \\
HiSymGeo & 33.15 & 38.14 & 35.25 & 39.77 & 21.34 & 26.22 & 19.32 & 24.36 \\
\textbf{Ours}
& \textbf{45.07} & \textbf{50.49}
& \textbf{49.23} & \textbf{53.34}
& \textbf{34.67} & \textbf{39.22}
& \textbf{36.18} & \textbf{40.80} \\
\bottomrule
\end{tabular}
\caption{Cross-domain generalization results on the CVROGL dataset. Ground $\rightarrow$ Drone denotes training on the Ground-to-Satellite setting and evaluation on the Drone-to-Satellite setting, while Drone $\rightarrow$ Ground denotes the reverse transfer direction.}
\label{tab:cross_domain_results}
\end{table*}

\begin{table*}
\centering
\begin{tabular}{ccccccccc}
\toprule
\multirow{3}{*}{$\mathcal{L}_{\mathrm{lc}}$}
& \multicolumn{4}{c}{Drone $\rightarrow$ Satellite}
& \multicolumn{4}{c}{Ground $\rightarrow$ Satellite} \\
\cmidrule(lr){2-5} \cmidrule(lr){6-9}
& \multicolumn{2}{c}{Validation}
& \multicolumn{2}{c}{Test}
& \multicolumn{2}{c}{Validation}
& \multicolumn{2}{c}{Test} \\
\cmidrule(lr){2-3} \cmidrule(lr){4-5}
\cmidrule(lr){6-7} \cmidrule(lr){8-9}
& Acc@50 & Acc@25
& Acc@50 & Acc@25
& Acc@50 & Acc@25
& Acc@50 & Acc@25 \\
\midrule
w/o
& 57.20 & 65.44
& 60.95 & 69.06
& 46.80 & 51.03
& 47.89 & 51.90 \\
Ours
& \textbf{60.56} & \textbf{67.61}
& \textbf{66.19} & \textbf{72.05}
& \textbf{48.00} & \textbf{52.00}
& \textbf{50.05} & \textbf{53.96} \\
\bottomrule
\end{tabular}
\caption{Ablation study on the classification-centerness consistency loss $\mathcal{L}_{\mathrm{lc}}$ on the CVROGL dataset.}
\label{tab:ablation_lcc}
\end{table*}


\subsection{Ablation Study}
Table~\ref{tab:lcl_dacpm_ablation} investigates the contributions of $\mathcal{L}_{lc}$ and DACPM. Compared with the baseline, introducing DACPM alone improves validation Acc@50 and Acc@25 by 2.27 and 1.95 percentage points, respectively. Using $\mathcal{L}_{lc}$ alone yields larger improvements on the test set, increasing Acc@50 and Acc@25 by 0.82 and 2.16 points. When both components are enabled, the model achieves the best performance across all metrics, outperforming the baseline by 3.47/2.92 points on validation and 2.67/2.37 points on test in terms of Acc@50/Acc@25. These results demonstrate that $\mathcal{L}_{lc}$ and DACPM provide complementary benefits, and their combination produces more accurate and robust ground-to-satellite localization.

\noindent\textbf{Quantitative Analysis of SCP and FCP.}
To investigate the individual and joint contributions of SCP and FCP, we evaluate four component configurations on CVROGL. As shown in Table~\ref{tab:trogeo_variants}, both components individually improve localization performance on the Drone $\rightarrow$ Satellite test set. Specifically, introducing SCP improves Acc@50 and Acc@25 by $9.15$ and $13.26$ percentage points, respectively, while introducing FCP yields corresponding improvements of $10.69$ and $15.11$ percentage points. In the Ground $\rightarrow$ Satellite setting, the effects of the individual components vary across evaluation metrics. SCP improves test Acc@75 by $4.01$ percentage points, whereas FCP alone yields no improvement on the test set.

Combining SCP and FCP achieves the best performance in 10 of the 12 reported evaluation results. On the Drone $\rightarrow$ Satellite test set, the joint configuration improves Acc@75, Acc@50, and Acc@25 by $5.96$, $13.98$, and $15.83$ percentage points over the configuration without either component, respectively. In the Ground $\rightarrow$ Satellite setting, the joint configuration achieves the highest accuracy across all three metrics on the validation set and the highest Acc@50 and Acc@25 on the test set. These observations suggest that the joint use of spatial and frequency-domain perception generally yields better localization performance than either component alone, although their individual contributions vary across query views and evaluation criteria.

\begin{figure}[t]
    \centering
    \includegraphics[width=\linewidth]{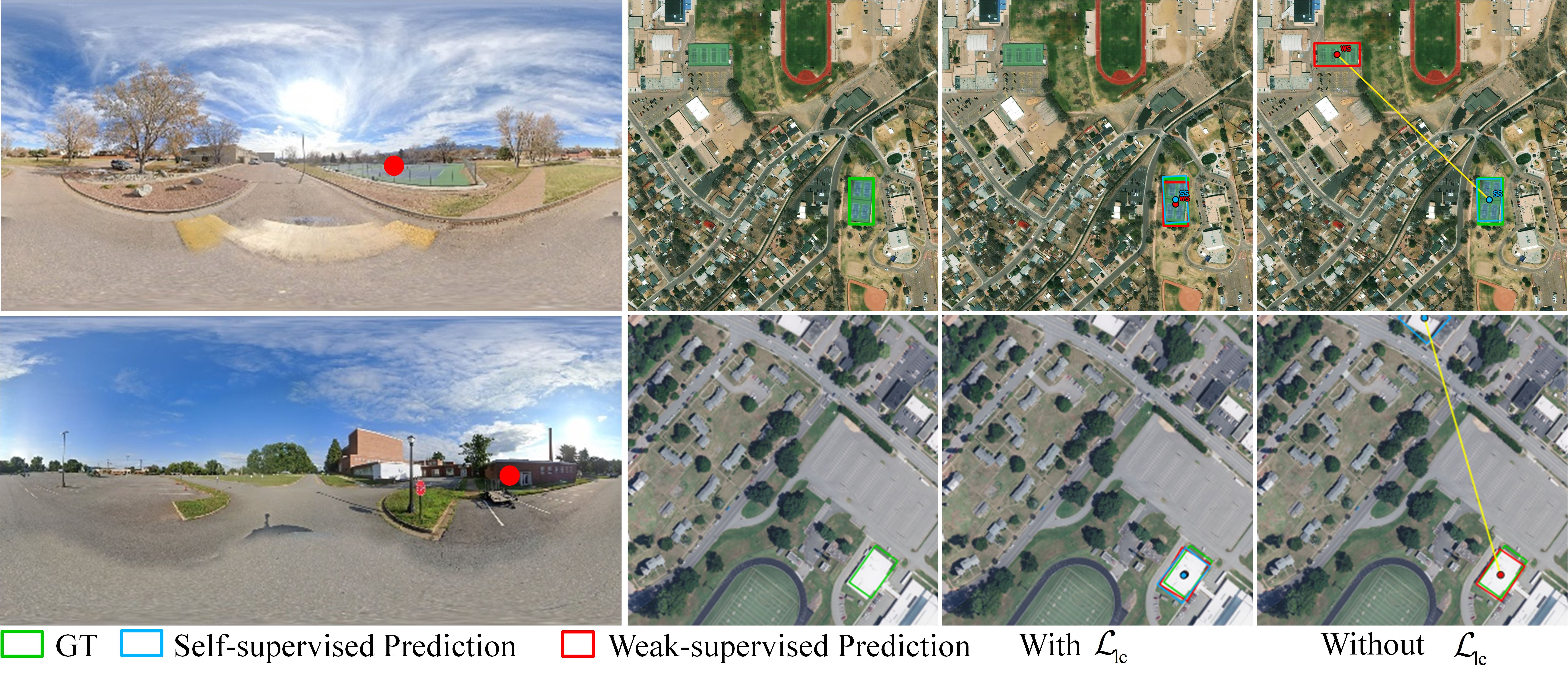}
    \caption{Qualitative ablation study of the localization consistency loss $\mathcal{L}_{\mathrm{lc}}$ on the CVROGL ground-to-satellite setting. From left to right, each row shows the ground-view query, the corresponding satellite image with the ground-truth annotation, and the localization results with and without $\mathcal{L}_{\mathrm{lc}}$, respectively. Green, cyan, and red boxes denote the ground truth, self-supervised prediction, and weakly supervised prediction, respectively. Introducing $\mathcal{L}_{\mathrm{lc}}$ reduces the discrepancy between the two prediction branches and improves their alignment with the ground truth.}
    \label{fig:localization_consistency_ablation}
\end{figure}

\noindent\textbf{Effect of the localization consistency loss.}
Figure~\ref{fig:localization_consistency_ablation} qualitatively illustrates the effect of $\mathcal{L}_{\mathrm{lc}}$ using two representative ground-to-satellite examples. Without $\mathcal{L}_{\mathrm{lc}}$, the self-supervised and weakly supervised branches may produce substantially different localization results. In the first example, the weakly supervised prediction is incorrectly displaced toward a distant region, whereas in the second example, the self-supervised prediction deviates considerably from the target. The long yellow lines further highlight the large spatial discrepancy between the two branches. By introducing $\mathcal{L}_{\mathrm{lc}}$, their predictions become closely aligned with each other and show better agreement with the ground-truth boxes in terms of center position and geometric configuration. These observations demonstrate that the localization consistency loss effectively suppresses branch-specific localization drift and encourages more accurate and stable OBB predictions.

\begin{figure}
    \centering
  \includegraphics[width=1\linewidth]{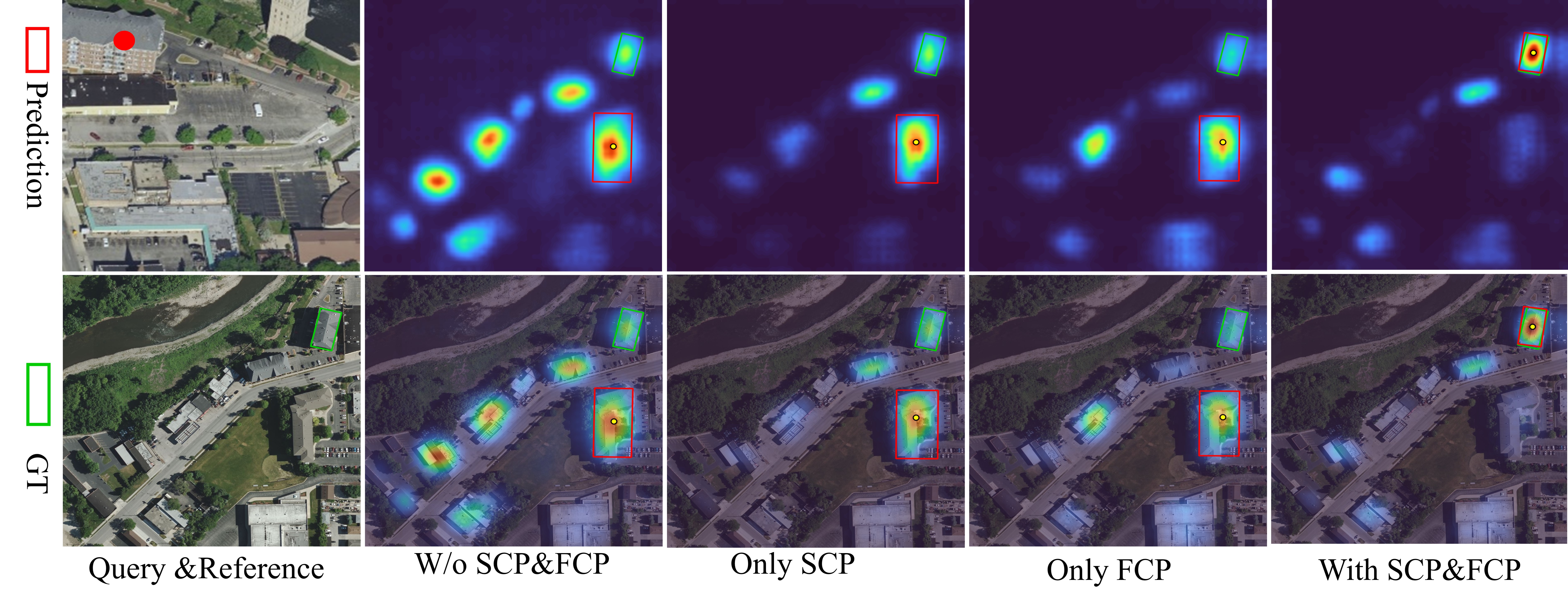}
  \caption{Visualization results. 
Red points denote query click coordinates, green boxes denote ground-truth annotations, and red oriented bounding boxes denote predicted results.}
  \label{fig:ablation_DACPM}
\end{figure}

\noindent\textbf{Qualitative Analysis of SCP and FCP.}
To further investigate the contributions of SCP and FCP, we visualize the feature responses and corresponding OBB predictions under different component configurations. As shown in Fig.~\ref{fig:ablation_DACPM}, without either component, the feature responses are spatially dispersed, and the predicted OBBs exhibit noticeable deviations from the ground truth. Introducing SCP or FCP individually improves the concentration of feature responses around the target, although background responses and geometric discrepancies remain. When both components are incorporated, the feature responses become more concentrated within the target region, and the predicted OBBs exhibit closer geometric alignment with the ground truth. These observations suggest that SCP and FCP provide complementary contributions to target discrimination and oriented localization.

\subsection{Cross-domain Generalization.}
To investigate the generalization performance of H2RBoxGeo across different query-view domains, we conduct cross-domain experiments on CVROGL under two transfer settings: Ground $\rightarrow$ Drone and Drone $\rightarrow$ Ground, where the models are trained on one query-view domain and evaluated on the other. As shown in Table~\ref{tab:cross_domain_results}, H2RBoxGeo achieves the highest localization accuracy across both transfer directions and evaluation splits. In the Ground $\rightarrow$ Drone setting, H2RBoxGeo achieves test Acc@50 and Acc@25 scores of $49.23\%$ and $53.34\%$, outperforming the corresponding strongest baselines by $5.65$ and $3.19$ percentage points, respectively. In the Drone $\rightarrow$ Ground setting, the corresponding scores are $36.18\%$ and $40.80\%$, with improvements of $2.57$ and $2.05$ percentage points, respectively. Moreover, H2RBoxGeo achieves higher Acc@50 than Acc@25 in terms of performance gains over the strongest baselines across both transfer directions and evaluation splits. These results suggest that H2RBoxGeo maintains a relative localization advantage over the compared methods when generalizing across different query-view domains, particularly under the stricter localization criterion.


\begin{table*}[t]
\centering
\scriptsize
\setlength{\tabcolsep}{3.5pt}
\renewcommand{\arraystretch}{1.15}
\begin{tabular}{l c cccc cccc}
\toprule
\multirow{3}{*}{Method}
& \multirow{3}{*}{Setting}
& \multicolumn{8}{c}{Ground $\rightarrow$ Satellite} \\
\cmidrule(lr){3-10}
& & \multicolumn{4}{c}{Validation} & \multicolumn{4}{c}{Test} \\
\cmidrule(lr){3-6} \cmidrule(lr){7-10}
& & \shortstack{mIoU$\uparrow$\\(\%)} & \shortstack{mDice$\uparrow$\\(\%)} & \shortstack{AAE$\downarrow$\\($m^2$)} & \shortstack{ME$\downarrow$\\($m$)} & \shortstack{mIoU$\uparrow$\\(\%)} & \shortstack{mDice$\uparrow$\\(\%)} & \shortstack{AAE$\downarrow$\\($m^2$)} & \shortstack{ME$\downarrow$\\($m$)} \\
\midrule
Sample4Geo  & Sup. & 5.03 & 6.94 & 2403.32 & 128.58 & 6.26 & 8.57 & 2347.28 & 130.22 \\
DetGeo  & Sup. & 34.76 & 39.18 & 1229.54 & 100.46 & 34.04 & 38.69 & 1721.25 & 103.39 \\
TROGeo & Sup. & 38.79 & 43.76 & \textbf{1169.61} & \textbf{90.59} & 38.12 & 43.34 & \textbf{1126.56} & 95.02 \\
HiSymGeo & Sup. & 35.93 & 40.84 & 1378.68 & 95.32 & 35.76 & 41.00 & 1594.94 & 98.95 \\
\midrule
Ours & Unsup. & \textbf{39.29} & \textbf{44.35} & 1370.52 & 90.69 & \textbf{40.29} & \textbf{45.66} & 1400.51 & \textbf{87.18} \\
\bottomrule
\end{tabular}
\caption{Comparison of segmentation performance on the CVOGL-Seg dataset under the ground-to-satellite setting. ``Sup.'' and ``Unsup.'' denote supervised and unsupervised settings, respectively. Higher mIoU and mDice values indicate better performance, whereas lower AAE and ME values are preferred.}
\label{tab:ground_to_satellite_comparison}
\end{table*}

\subsection{Comparison of Segmentation Performance.}
To further investigate the potential of OBB-based localization for downstream segmentation, we evaluate whether OBBs learned from HBB annotations can provide more effective spatial prompts for SAM than directly predicted HBBs. Table~\ref{tab:ground_to_satellite_comparison} presents the segmentation results on CVOGL-Seg under the Ground $\rightarrow$ Satellite setting. All localization models are trained using HBB annotations from the CVOGL training set and evaluated on the validation and test sets of CVOGL-Seg. The baseline methods are trained to predict HBBs, which are directly used as box prompts for SAM. In contrast, H2RBoxGeo learns to predict OBBs from the same HBB annotations and uses the enclosing rectangles of the predicted OBBs as box prompts for SAM.

H2RBoxGeo achieves the highest mIoU and mDice on both the validation and test sets. On the validation set, it achieves an mIoU of $39.29\%$ and an mDice of $44.35\%$, outperforming TROGeo by $0.50$ and $0.59$ percentage points, respectively. On the test set, the corresponding scores reach $40.29\%$ and $45.66\%$, with improvements of $2.17$ and $2.32$ percentage points, respectively. In addition, H2RBoxGeo achieves the lowest ME of $87.18$~m on the test set, although TROGeo achieves a lower AAE. These results suggest that OBB-based localization learned from HBB annotations can also benefit downstream segmentation, even when only the enclosing rectangles of the predicted OBBs are provided as box prompts.

\noindent\textbf{Sensitivity Analysis of the Loss Weight.}
To investigate the contribution of the localization consistency loss and the sensitivity of localization performance to its weight, we conduct experiments with different values of $\lambda$ on the Ground $\rightarrow$ Satellite validation set of CVROGL. Specifically, we vary $\lambda$ from $0$ to $1.2$, where $\lambda=0$ corresponds to training without the localization consistency loss. As shown in Fig.~\ref{fig:loss_weight_sensitivity}, localization performance exhibits a non-monotonic trend as $\lambda$ increases. Acc@50 remains at $46.80\%$ for both $\lambda=0$ and $\lambda=0.2$, and reaches the highest value of $48.00\%$ at $\lambda=0.4$, representing an improvement of $1.20$ percentage points over the setting without the localization consistency loss. Further increasing $\lambda$ to $0.6$ reduces Acc@50 to $45.40\%$. Although localization performance partially recovers at larger weights, none of the remaining configurations surpasses the performance obtained with $\lambda=0.4$. 

\begin{table*}[t]
\centering
\small
\setlength{\tabcolsep}{4pt}
\renewcommand{\arraystretch}{1.15}
\begin{tabular}{lcccccccc}
\toprule
\multirow{2}{*}{Method}
& \multicolumn{4}{c}{Drone $\rightarrow$ Satellite}
& \multicolumn{4}{c}{Ground $\rightarrow$ Satellite} \\
\cmidrule(lr){2-5} \cmidrule(lr){6-9}
& \multicolumn{2}{c}{Validation}
& \multicolumn{2}{c}{Test}
& \multicolumn{2}{c}{Validation}
& \multicolumn{2}{c}{Test} \\
\cmidrule(lr){2-3} \cmidrule(lr){4-5} \cmidrule(lr){6-7} \cmidrule(lr){8-9}
& Acc@50 & Acc@25
& Acc@50 & Acc@25
& Acc@50 & Acc@25
& Acc@50 & Acc@25 \\
\midrule
SAFA              & 6.39  & 36.19 & 6.58  & 37.41 & 3.25  & 20.59 & 3.08  & 22.20 \\
GeoDTR+           & 3.68  & 15.71 & 4.73  & 16.03 & 1.95  & 14.08 & 5.14  & 14.19 \\
Sample4Geo        & 24.60 & 32.50 & 7.15  & 32.50 & 5.63  & 21.77 & 4.12  & 25.02 \\
\midrule
VAGeo             & 59.59 & 64.25 & 61.87 & 66.19 & 44.42 & 47.56 & 45.22 & 48.21 \\
OCGNet            & 61.86 & 66.52 & 63.93 & 68.35 & 44.20 & 48.54 & 47.69 & \textbf{51.49} \\
GeoFormer         & 65.87 & 72.26 & 68.96 & 73.79 & 43.99 & 49.30 & 45.32 & 49.54 \\
TROGeo$^{*}$      & 66.09 & 72.05 & 68.76 & 75.02 & 45.29 & 49.84 & 45.94 & 50.57 \\
\midrule
\textbf{TROGeo+DACPM} & \textbf{67.28} & \textbf{74.87} & \textbf{70.09} & \textbf{76.05} & \textbf{46.26} & \textbf{50.92} & \textbf{47.74} & 50.15 \\
\bottomrule
\end{tabular}
\caption{Evaluation of DACPM integrated into TROGeo on the CVOGL dataset. TROGeo$^{*}$ and TROGeo+DACPM are trained and evaluated under identical experimental settings. All results are reported in \%. The best result in each column is highlighted in bold.}
\label{tab:Hbox_supervised_results}
\end{table*}    

\noindent\textbf{Generalizability of DACPM.}
To investigate whether DACPM can be applied beyond the H2RBoxGeo framework, we integrate it into TROGeo~\cite{zhang2025breaking} and evaluate its localization performance on the CVOGL dataset. Both TROGeo and TROGeo+DACPM are trained and evaluated under identical experimental settings. For a comprehensive comparison, we also include representative retrieval-based methods, namely SAFA~\cite{shi2019spatial}, GeoDTR+~\cite{zhang2024geodtr+}, and Sample4Geo~\cite{deuser2023sample4geo}, as well as detection-based methods, including VAGeo~\cite{li2025vageo}, OCGNet~\cite{huang2025object}, and GeoFormer~\cite{zhang2025geoformer}.

As shown in Table~\ref{tab:Hbox_supervised_results}, incorporating DACPM into TROGeo improves localization performance in seven of the eight reported evaluation results. In the Drone $\rightarrow$ Satellite setting, TROGeo+DACPM improves Acc@50 and Acc@25 by $1.19$ and $2.82$ percentage points on the validation set, and by $1.33$ and $1.03$ percentage points on the test set, respectively. In the Ground $\rightarrow$ Satellite setting, the corresponding improvements on the validation set are $0.97$ and $1.08$ percentage points. On the test set, Acc@50 increases by $1.80$ percentage points, whereas Acc@25 decreases slightly by $0.42$ percentage points. These results suggest that the performance benefits of DACPM are not restricted to the H2RBoxGeo framework and that DACPM can also be integrated into existing cross-view localization methods.

\noindent\textbf{Target-size Analysis.} As shown in Fig.~\ref{fig:cross_domain_target_sizes}, localization performance is strongly affected by target size and evaluation threshold. Large targets consistently achieve the highest accuracy, followed by medium and small targets, across both cross-domain tasks and data splits. For drone-to-satellite localization, the validation accuracy of large targets decreases from 76.91\% at Acc@25 to 33.55\% at Acc@75, while the corresponding test accuracy decreases from 80.53\% to 34.61\%. A similar trend is observed for ground-to-satellite localization, where the accuracy of large targets decreases from 56.48\% to 29.73\% on the validation set and from 58.57\% to 29.95\% on the test set. Drone-to-satellite localization consistently outperforms ground-to-satellite localization for medium and large targets, whereas the results for small targets vary across the validation and test sets. In particular, small-target accuracy approaches zero under the strict Acc@75 criterion, indicating that precise cross-domain localization remains challenging when targets occupy limited spatial regions. Overall, the consistent trends between the validation and test sets demonstrate the robustness of the model while highlighting the importance of target scale in cross-domain localization.


\begin{table*}[t]
\centering
\scriptsize
\setlength{\tabcolsep}{2.8pt}
\renewcommand{\arraystretch}{1.15}
\begin{tabular}{llcccccccccccc}
\toprule
\multirow{3}{*}{Method} & \multirow{3}{*}{Aspect Ratio} & \multicolumn{6}{c}{Drone $\rightarrow$ Satellite} & \multicolumn{6}{c}{Ground $\rightarrow$ Satellite} \\
\cmidrule(lr){3-8} \cmidrule(lr){9-14}
& & \multicolumn{3}{c}{Validation} & \multicolumn{3}{c}{Test} & \multicolumn{3}{c}{Validation} & \multicolumn{3}{c}{Test} \\
\cmidrule(lr){3-5} \cmidrule(lr){6-8} \cmidrule(lr){9-11} \cmidrule(lr){12-14}
& & Acc@25 & Acc@50 & Acc@75 & Acc@25 & Acc@50 & Acc@75 & Acc@25 & Acc@50 & Acc@75 & Acc@25 & Acc@50 & Acc@75 \\
\midrule
\multirow{3}{*}{Ours} & $r<1.5$ & 67.06 & 62.16 & 27.65 & 71.33 & 67.79 & 28.32 & 55.69 & 51.96 & 24.12 & 55.75 & 53.81 & 25.84 \\
& $r\geq1.5$ & 68.28 & 58.60 & 22.52 & 73.04 & 63.97 & 25.49 & 47.46 & 43.10 & 19.61 & 51.47 & 44.85 & 21.08 \\
\bottomrule
\end{tabular}
\caption{Localization performance of H2RBoxGeo on CVROGL under different target aspect ratios. All results are reported in \%.}
\label{tab:ours_aspect_ratio_results}
\end{table*}

\subsection{Analysis of Target Aspect Ratio.}
To investigate the relationship between target geometry and localization performance, we partition the target instances in CVROGL into two subsets according to their aspect ratio $r$, defined as the ratio of the longer side to the shorter side of the ground-truth OBB. Specifically, targets with $1.0\leq r<1.5$ are categorized as near-square targets, while those with $r\geq1.5$ are categorized as elongated targets.

As shown in Table~\ref{tab:ours_aspect_ratio_results}, in the Drone $\rightarrow$ Satellite setting, elongated targets achieve slightly higher Acc@25 than near-square targets on both the validation and test sets, with differences of $1.22$ and $1.71$ percentage points, respectively. However, their Acc@50 is lower by $3.56$ and $3.82$ percentage points, while their Acc@75 is lower by $5.13$ and $2.83$ percentage points, respectively. In the Ground $\rightarrow$ Satellite setting, near-square targets consistently achieve higher localization accuracy across all evaluated rIoU thresholds. On the test set, the performance differences between the two subsets are $4.28$, $8.96$, and $4.76$ percentage points at Acc@25, Acc@50, and Acc@75, respectively.

Overall, elongated targets exhibit lower localization accuracy at Acc@50 and Acc@75 across both query views and evaluation splits. These results suggest that accurate OBB localization remains more challenging for targets with larger aspect ratios, particularly in the Ground $\rightarrow$ Satellite setting.

\begin{figure}
    \centering
    \includegraphics[width=\linewidth]{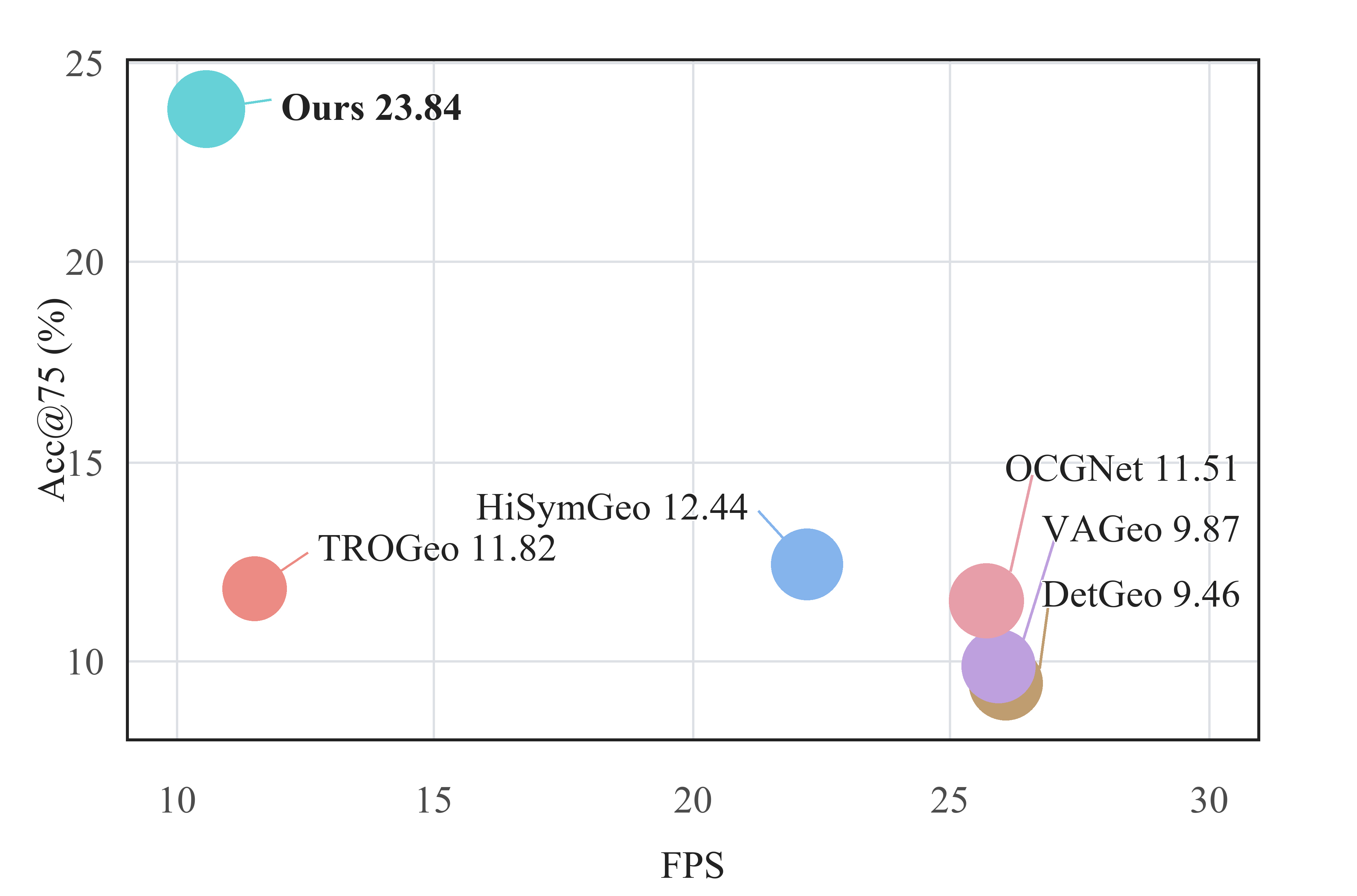}
    \caption{Accuracy--efficiency comparison on the ground-to-satellite test set. 
    The horizontal and vertical axes represent inference speed (FPS) and 
    Acc@75 (\%), respectively, while the bubble area is proportional to the 
    number of model parameters. The numerical annotations report the exact 
    Acc@75 values. Inference speed is measured on an NVIDIA Tesla V100 using 
    FP32 precision with a batch size of 1.}
    \label{fig:ground_satellite_efficiency}
\end{figure}

\begin{figure}
    \centering
  \includegraphics[width=1\linewidth]{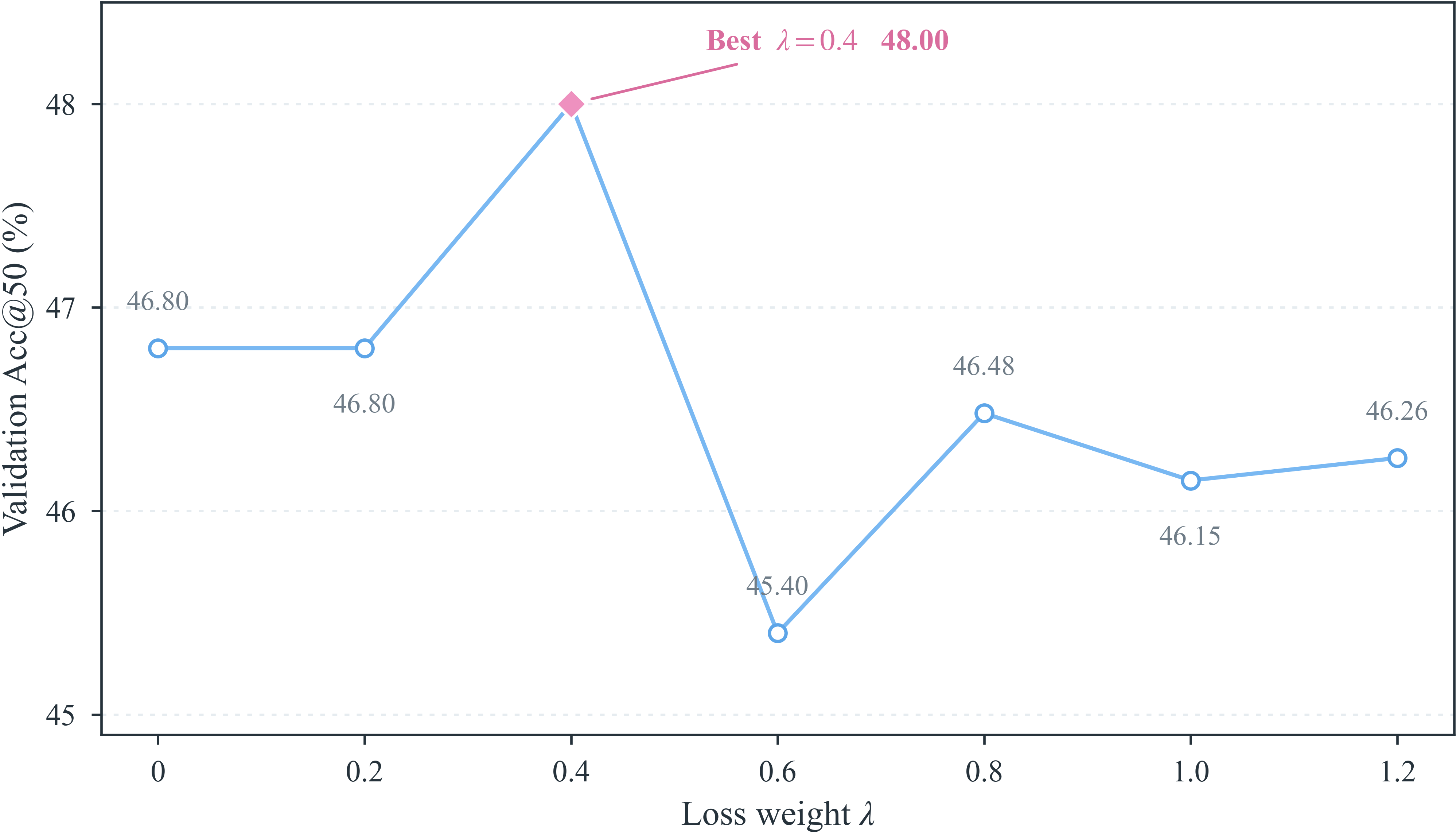}
\caption{Sensitivity analysis of the loss weight $\lambda$ for ground-to-satellite localization. Validation Acc@50 is reported under different weight settings, with the best performance of 48.00\% achieved at $\lambda=0.4$.}
  \label{fig:loss_weight_sensitivity}
\end{figure}

\begin{figure}[t]
    \centering
    \includegraphics[width=\linewidth]{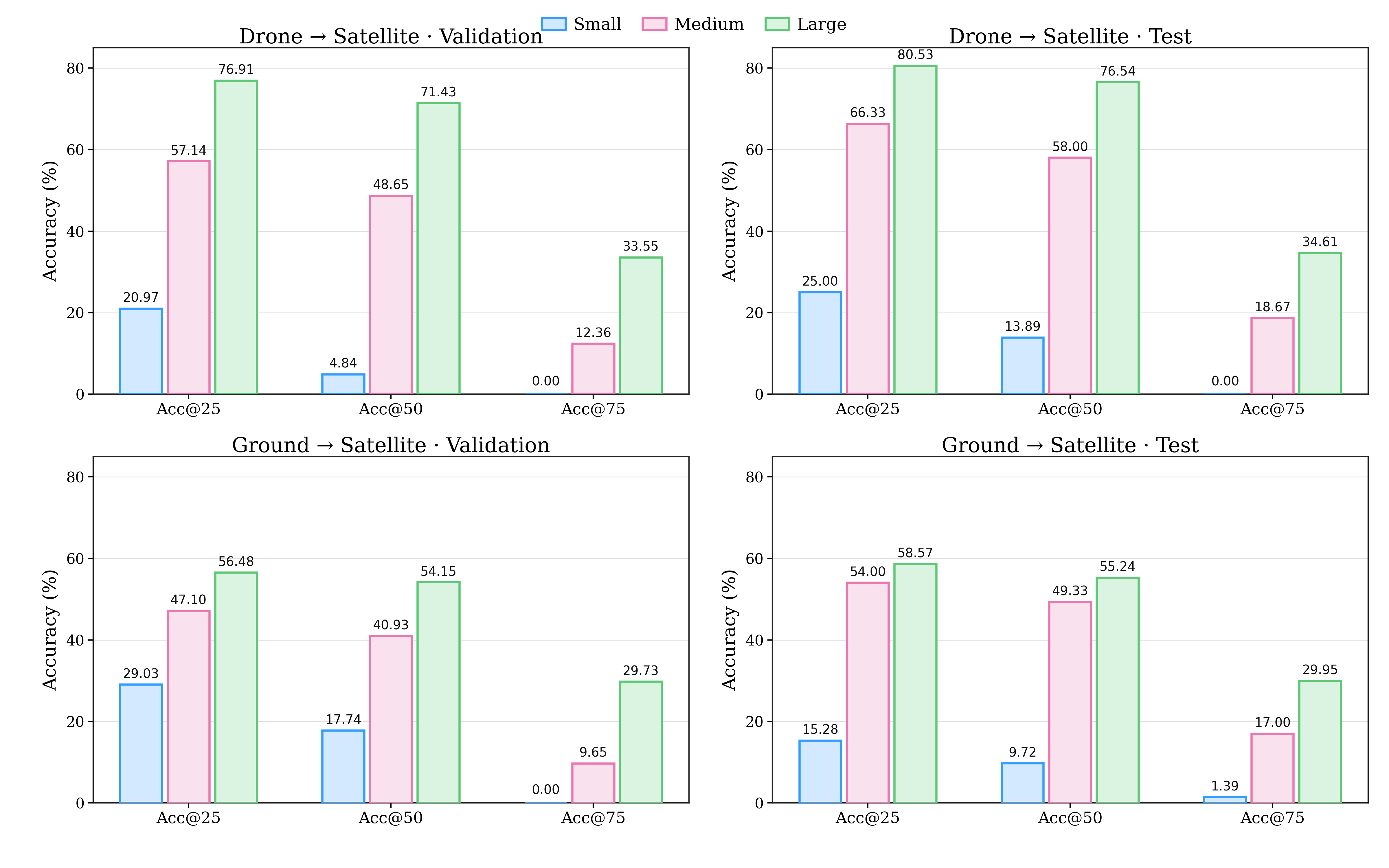}
    \caption{Cross-domain localization performance across target sizes. Acc@25, Acc@50, and Acc@75 are reported for small, medium, and large targets on the validation and test sets of drone-to-satellite and ground-to-satellite localization tasks.}
    \label{fig:cross_domain_target_sizes}
\end{figure}

\noindent\textbf{Localization Accuracy, Inference Speed, and Parameter Count.}
To further characterize the performance of HBB-to-OBB CVOGL, we compare the localization accuracy and inference speed of H2RBoxGeo with those of fully supervised OBB localization methods on the Ground $\rightarrow$ Satellite test set. As shown in Fig.~\ref{fig:ground_satellite_efficiency}, the fully supervised baselines exhibit varying inference speeds, with Acc@75 ranging from $9.46\%$ to $12.44\%$. In comparison, H2RBoxGeo achieves an Acc@75 of $23.84\%$ using only HBB annotations during training. In particular, at an inference speed close to that of TROGeo, H2RBoxGeo achieves an improvement of $12.02$ percentage points in Acc@75. Although several baselines operate at higher inference speeds, H2RBoxGeo achieves the highest localization accuracy at the evaluated rIoU threshold without direct OBB supervision.

\noindent\textbf{Visualization Analysis  }
As shown in Fig.~\ref{fig:suppl_visual_fig}, we provide qualitative comparisons on both drone-to-satellite (left) and ground-to-satellite (right) localization tasks. Despite substantial cross-view appearance variations, scale changes, and interference from repetitive structures, our method consistently produces predictions that closely overlap with the ground-truth regions, including targets with diverse geometric configurations. In contrast, HiSymGeo is frequently distracted by background textures and exhibits widespread noisy activations, leading to localization on incorrect but visually similar objects. Although TROGeo and CVOS generate relatively smoother response maps, they still contain multiple competing peaks and often select incorrect target instances. Our response maps are noticeably cleaner and more concentrated around the true targets, while irrelevant background responses are effectively suppressed. These results demonstrate that the proposed method learns more discriminative cross-view representations and achieves greater robustness in complex urban and natural environments.

\begin{figure}
    \centering
    \includegraphics[width=\linewidth]{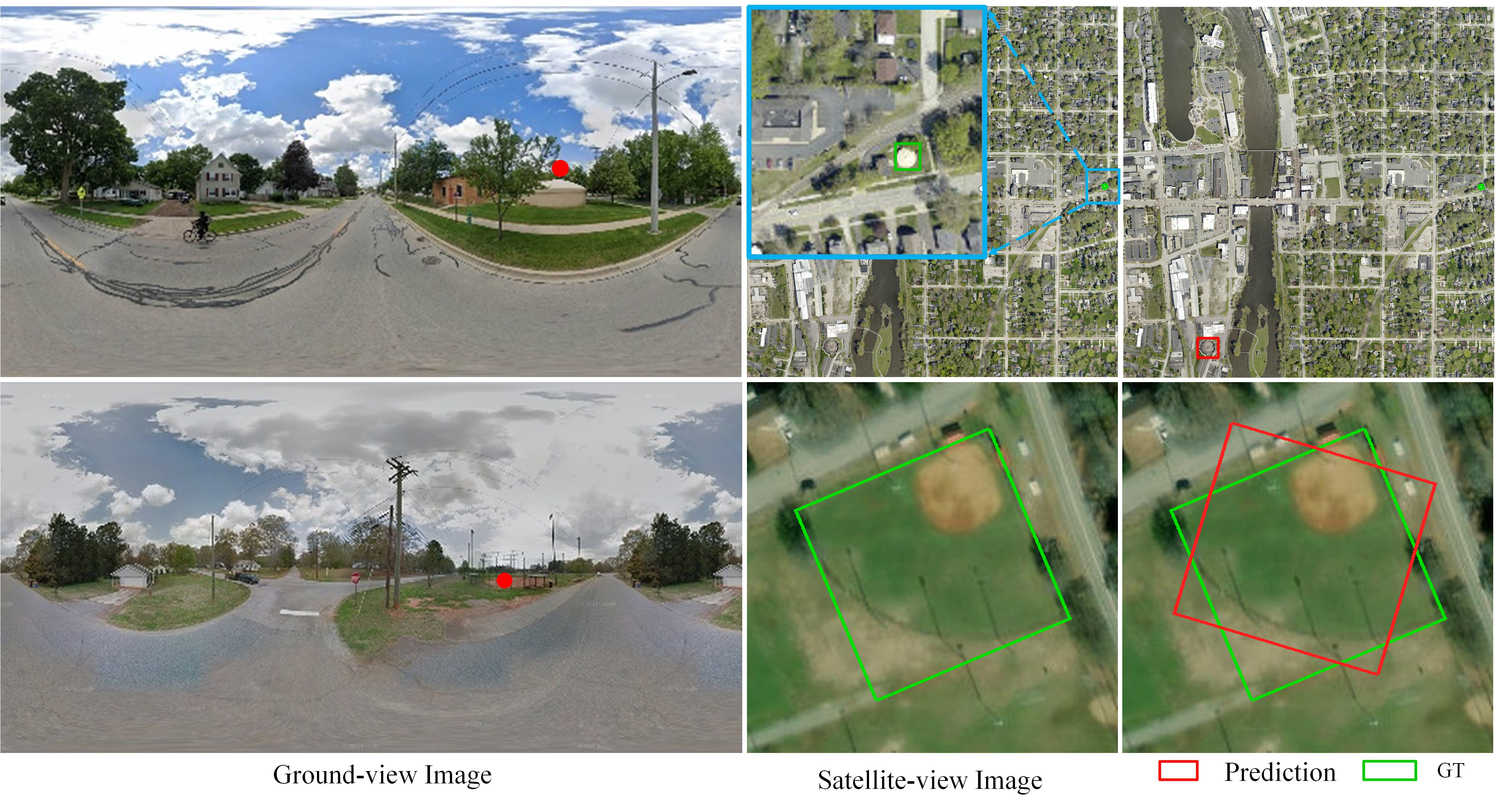}
    \caption{Representative failure cases of H2RBoxGeo in the Ground $\rightarrow$ Satellite setting. The top row illustrates incorrect localization of a small target, while the bottom row illustrates an orientation estimation error for a near-square target. Red and green boxes denote the predicted and ground-truth OBBs, respectively.}
    \label{fig:failure_case_analysis}
\end{figure}

\noindent\textbf{Failure Case Analysis.}
Fig.~\ref{fig:failure_case_analysis} illustrates two representative failure cases of H2RBoxGeo in the Ground $\rightarrow$ Satellite setting. In the first case, the target occupies a small spatial region in the satellite reference image, and the predicted OBB is located in an incorrect region. The limited visual details of such small targets may make cross-view correspondence difficult to establish. In the second case, the predicted OBB approximately captures the spatial extent and position of the target but exhibits a noticeable orientation discrepancy with respect to the ground-truth OBB. This discrepancy may arise from the geometric symmetry of the near-square target, which makes orientation estimation particularly ambiguous under HBB-only supervision. These observations suggest that small-target localization and orientation estimation for geometrically ambiguous targets warrant further investigation in HBB-to-OBB CVOGL.

\begin{figure*}[t]
    \centering
    \includegraphics[width=\linewidth]{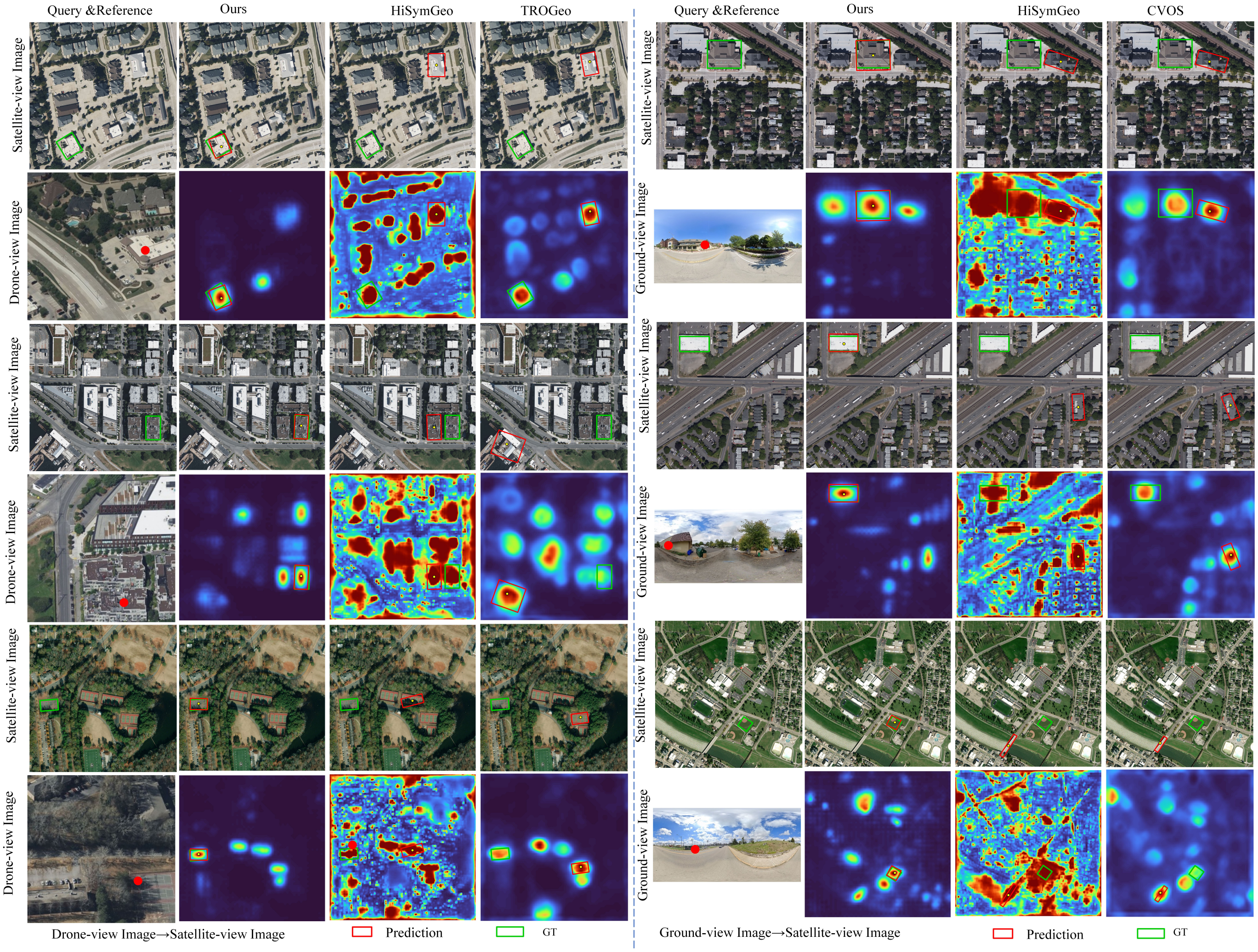}
    \caption{Qualitative comparison of cross-view geo-localization results. The left and right panels present drone-to-satellite and ground-to-satellite localization, respectively. Red and green boxes indicate the predicted and ground-truth target regions. Compared with existing methods, our method produces more accurate localization results and cleaner, more concentrated response maps with less background noise.}
    \label{fig:suppl_visual_fig}
\end{figure*}

\section{Discussion and Conclusion}
In this work, we introduce HBB-to-OBB CVOGL to address the limitations of HBB-based target representations and reduce the reliance on OBB annotations in cross-view object geo-localization. To facilitate research on this task, we establish the CVROGL benchmark and propose H2RBoxGeo, a weakly supervised framework that learns oriented object localization using only HBB annotations. Experimental results show that H2RBoxGeo achieves competitive localization performance compared with fully supervised OBB localization methods. Furthermore, the segmentation experiments suggest the potential of weakly supervised OBB localization for downstream applications.

As an initial exploration of HBB-to-OBB CVOGL, we identify the following challenges and potential directions for future research.

\noindent\textbf{1) Small-Target Localization.}
Small-target localization remains challenging in HBB-to-OBB CVOGL, particularly when targets occupy limited spatial regions in satellite reference images. Future research could explore multi-scale feature learning, feature pyramid networks (FPNs), and high-resolution feature representations to preserve fine-grained spatial information and improve cross-view correspondence for small targets.

\noindent\textbf{2) Geometric Ambiguity and Orientation Estimation.}
The absence of direct orientation supervision introduces challenges in estimating target orientations, particularly for objects with geometric symmetry or ambiguous spatial structures. Future research could investigate symmetry-aware geometric modeling, orientation-sensitive feature learning, and uncertainty-aware orientation estimation to better characterize and alleviate such geometric ambiguity.

\noindent\textbf{3) Localization Accuracy and Inference Speed.}
Further improvements in both localization accuracy and inference speed remain desirable for HBB-to-OBB CVOGL. Future research could investigate more effective cross-view feature interaction mechanisms, lightweight network architectures, and efficient geometric representation learning to achieve a better balance between localization accuracy and inference speed.

We hope that the introduced task, benchmark, and baseline method will provide a foundation for further research on HBB-to-OBB CVOGL.

\section*{Acknowledgments}
This should be a simple paragraph before the References to thank those individuals and institutions who have supported your work on this article.



\bibliographystyle{IEEEtran}
\bibliography{tgrs}

\newpage

 




\vfill

\end{document}